\documentclass[11pt]{mystyle}

\usepackage[numbers,sort&compress]{natbib}
\usepackage{fontawesome5}
\AddToHook{package/axessibility/after}{\pdfminorversion=7\relax}

\usepackage{amsmath,amsfonts,bm}

\def\eqref#1{equation~\ref{#1}}

\def\1{\bm{1}}

\DeclareMathAlphabet{\mathsfit}{\encodingdefault}{\sfdefault}{m}{sl}
\SetMathAlphabet{\mathsfit}{bold}{\encodingdefault}{\sfdefault}{bx}{n}

\usepackage{multirow}
\usepackage{boldline}
\usepackage{pifont}
\usepackage{amssymb}
\usepackage{bm}

\usepackage{threeparttable}
\usepackage{tabularx}
\usepackage{float}
\usepackage{algorithm}
\usepackage{algpseudocode}
\usepackage[accsupp]{axessibility}  
\definecolor{Bpurple}{HTML}{BF40BF}
\definecolor{SCOrange}{HTML}{F4A261}
\definecolor{AccRed}{HTML}{A94031}
\definecolor{TpBlue}{HTML}{2D608E}
\definecolor{TaskGreen}{HTML}{43846A}

\usepackage{colortbl}
\usepackage{graphicx}
\usepackage{listings}
\usepackage{pgfplots}
\pgfplotsset{compat=1.18}
\usepgfplotslibrary{groupplots}
\usetikzlibrary{shapes.geometric}
\usepackage{capt-of}

\microtypesetup{expansion=true}
\newcommand{\proselines}{\setlength{\parfillskip}{0pt plus .30\linewidth}}
\appto{\absfont}{\proselines}
\DeclareCaptionJustification{proselines}{\proselines}
\makeatletter
\apptocmd{\ps@firststyle}{}{}{}
\makeatother
\definecolor{PreprintTitleBackground}{HTML}{FFF0D6}
\tcbset{titlebox/.append style={colback=PreprintTitleBackground,left=4mm,right=4mm}}

\newsavebox{\projectrowsbox}
\appto{\abscontent}{%
  \par\medskip
  {\normalfont\footnotesize
    \sbox{\projectrowsbox}{%
    \begin{tabular}{@{}>{\centering\arraybackslash}m{1.55em}@{\hspace{0.2em}}>{\sffamily\bfseries}l@{\quad}l@{}}
      \raisebox{-0.15\height}{\includegraphics[height=1.18em]{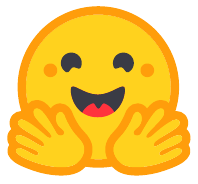}}
        & Training Datasets: & \url{https://huggingface.co/datasets/xyangzhou/SC-dLLM-Train} \\
      \raisebox{-0.15\height}{\includegraphics[height=1.18em]{Figures/HuggingFaceLogo.pdf}}
        & Models: & \url{https://huggingface.co/xyangzhou/SC-dLLM} \\
      \faGithub & GitHub: & \url{https://github.com/xyangzhou/SC-dLLM} \\
      \faEnvelope & Email: & \{\href{mailto:xinyangzhou@u.nus.edu}{xinyangzhou},
                   \href{mailto:zigeng99@u.nus.edu}{zigeng99},
                   \href{mailto:liqi@u.nus.edu}{liqi}\}@u.nus.edu,
                   \href{mailto:xinchao@nus.edu.sg}{xinchao}@nus.edu.sg
    \end{tabular}%
    }%
    \noindent\usebox{\projectrowsbox}\hfill
    \raisebox{\dimexpr(\ht\projectrowsbox-\dp\projectrowsbox-\height)/2\relax}{%
      \includegraphics[height=36pt]{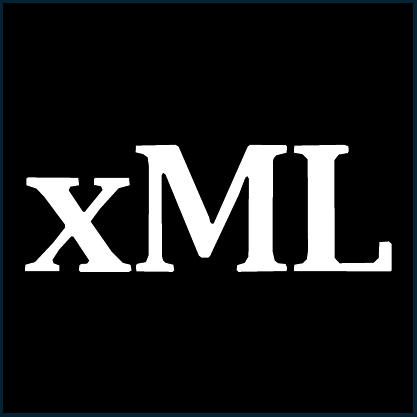}%
    }\kern 4pt\par
  }
}

\renewcommand{\Affilfont}{\centering\normalfont\fontsize{9}{11}\selectfont}
\newcommand{\paperauthors}{Xinyang Zhou, Zigeng Chen, Qi Li, Xinchao Wang}
\title{Into the Continuum:\\ Efficient Semi-Continuous Diffusion LLMs}
\runningtitle{Into the Continuum}
\author{\paperauthors\protect\footnotemark[2]
}
\affil{National University of Singapore, Singapore}
\date{}
\hypersetup{
  allcolors=black,
  urlcolor=Bpurple,
  filecolor=Bpurple,
  pdftitle={Into the Continuum: Efficient Semi-Continuous Diffusion LLMs},
  pdfauthor={\paperauthors}
}

\begin{document}
\begin{abstract}

Continuous diffusion language models refine partially resolved token representations across denoising steps, but learning this generation mechanism typically requires substantial training.
We present \textbf{Semi-Continuous Diffusion Language Model (SC-dLLM)}, the first low-data conversion of pretrained autoregressive (AR) LLMs to blockwise continuous-state generation. Joint endpoint reconstruction and interior denoising adapt the same predictor to MASK inputs, continuous states, and clean-token context. SC-dLLM starts each block from discrete masks, refines unresolved predictions through stochastic continuous states, and commits confident predictions to discrete tokens. This semi-continuous process lets unresolved positions retain and revise partial denoising states while completed tokens provide context for further generation. The 7B conversion uses approximately 1.1B additional training tokens, about $1/41$ of ELF's OpenWebText training budget.
Across seven benchmarks spanning code generation, mathematics, instruction following, and knowledge-intensive QA, our 1.5B and 7B models achieve overall scores of 46.8 and 63.89, outperforming their AR initializers, AR fine-tuning controls, Fast-dLLM v2, and Fast-dLLM v2-FT.
On HumanEval Plus and MBPP Plus, the 7B model outperforms Fast-dLLM v2 by 1.83 and 8.47 points while achieving 1.27$\times$ and 1.14$\times$ throughput, respectively.

\end{abstract}

\maketitle
\footnotetext[2]{Corresponding author.}

\par\smallskip
\noindent\begin{minipage}{\linewidth}
  \centering
  \captionsetup{type=figure,skip=4pt,font=footnotesize}
  \includegraphics[width=\linewidth]{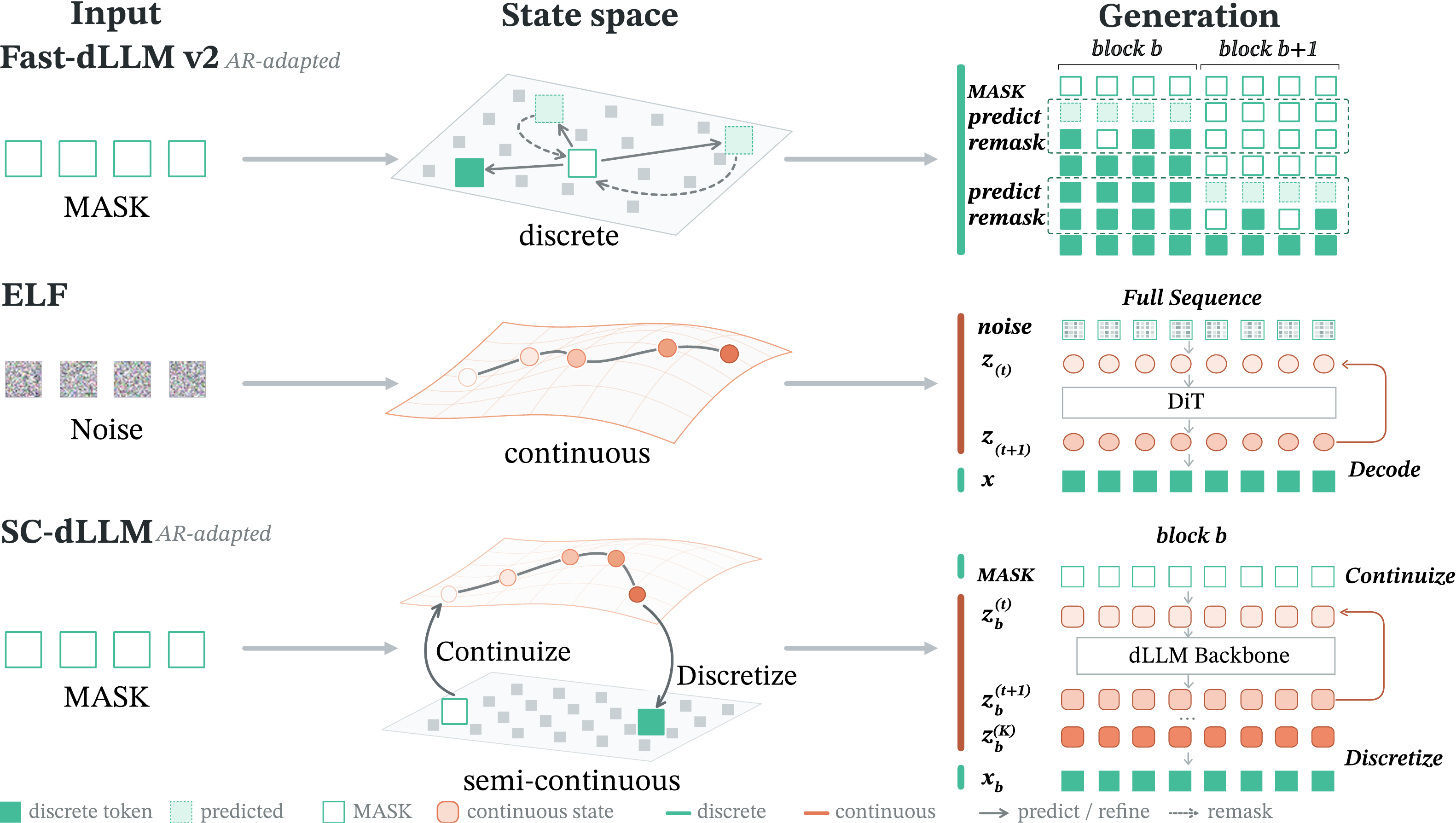}
  \caption{\textbf{Discrete, continuous, and semi-continuous generation.} Fast-dLLM v2 refines discrete predictions within each block through prediction and remasking. ELF starts from noise and evolves a full sequence in continuous space before decoding tokens. SC-dLLM adapts an AR backbone to start each block from masks, refine unresolved states continuously, and commit discrete tokens. Completed blocks provide context for subsequent blocks. Orange symbols denote continuous states. Filled and outlined green squares denote discrete tokens and masks, respectively.}
  \label{fig:intro-overview}
\end{minipage}\par
\newpage

\proselines
\setlength{\parskip}{0.62\baselineskip}
\section{Introduction}

Diffusion language models (DLMs) generate text by refining token predictions over multiple rounds. Block diffusion applies this process to successive blocks, allowing interdependent positions within each block to be updated in parallel~\citep{sahoo2024simple, wu2026fast, su2026data}.

What should an unresolved position carry from one refinement round to the next? Remasking maps distinct provisional predictions to the same MASK symbol. Continuous states preserve information about those predictions, so neighboring positions can use it in the next round of refinement~\citep{li2022diffusion, chen2026langflow, hu2026elf}. LangFlow, ELF, and RePlaid show that embedding-space generation can rival strong discrete DLMs~\citep{chen2026langflow, hu2026elf, yang2026continuous}.

Learning this form of refinement can take substantial training. On OpenWebText, ELF reports 45.2B effective training tokens and estimates 524.3B for LangFlow~\citep{hu2026elf}, based on LangFlow's training schedule~\citep{chen2026langflow}. Can a pretrained autoregressive (AR) LLM acquire this capability with a small adaptation budget? Directly adapting a Gaussian-start continuous model presents a challenge: the AR backbone must learn to form its first predictions from unfamiliar noisy inputs. In our AR-initialized LangFlow experiments, the model accurately reconstructs tokens from paired noisy states across much of the noise schedule, yet fails to produce complete responses on all 16 validation prompts during free generation (Appendix~\ref{app:langflow-results}). This gap suggests that accurate reconstruction of individual noisy states alone does not ensure reliable iterative generation.

Starting from MASK exposes a key compatibility problem. Fast-dLLM v2 learns masked-token prediction from AR weights, but does not train the predictor to consume continuous states as its next input~\citep{wu2026fast}. Masked Language Flow Models (MLFM) learn continuous refinement by adapting a pretrained masked diffusion model, inheriting its masked-token prediction capability~\citep{azangulov2026masked}. SC-dLLM must establish both capabilities from an AR checkpoint within a limited data budget: the same predictor must handle the MASK endpoint, interior continuous states, and clean-token context. Simply applying MLFM to Fast-dLLM v2 under our 1.1B-token adaptation budget yields only 8.10\% and 7.03\% accuracy on HumanEval Plus and MBPP Plus, respectively, showing that these components alone do not resolve this compatibility problem.

We therefore introduce \textbf{Semi-Continuous Diffusion Language Model (SC-dLLM)}, which progressively adapts a pretrained AR backbone to predict across these three input regimes (Figure~\ref{fig:intro-overview}). Unknown positions start from a fixed MASK embedding, allowing the first pass to predict from context rather than random noise. The MASK embedding and clean-token embedding define two noise-free endpoints, while intermediate continuous states retain and refine the evolving predictions.
To learn this process efficiently, a brief \emph{continuous endpoint initialization} first establishes same-position masked-token prediction from clean context. We then jointly train endpoint reconstruction and blockwise continuous interior denoising. Same-position supervision aligns each state's token posterior with the clean embedding estimate used in its next update, while endpoint updates retain prediction from MASK and clean-token conditioning. This joint adaptation makes the same predictor usable throughout the semi-continuous trajectory.
At inference, the model starts from MASK and iteratively refines unresolved positions in continuous space toward clean-token embeddings.

The 7B conversion uses approximately 1.1B additional training tokens, about $1/41$ of TESS 2's reported 45B adaptation tokens~\citep{tae2025tess} and $1/59$ of the 65B tokens used by CADD in its code-generation setting~\citep{zheng2026continuously}.
Across seven benchmarks, SC-dLLM outperforms its AR initializers, AR fine-tuning controls, Fast-dLLM v2, and Fast-dLLM v2-FT in overall score at both 1.5B and 7B. Training ablations favor continuous endpoint initialization and an intermediate noise scale. At that scale, mid-trajectory perturbations exceed the distance from MASK to the current candidate embedding severalfold. With weights fixed, resetting unresolved positions to MASK or removing sampling noise lowers average performance.

When we denoise a sub-block jointly through the full schedule, many predictions stabilize early, while others keep changing. Average confidence is high several denoising steps before the end. This motivates a confidence threshold for early commitment, letting the sampler skip denoising steps once a sub-block is complete.
At $\tau=0.9$, the 7B model improves HumanEval Plus and MBPP Plus scores over Fast-dLLM v2 while achieving 1.27$\times$ and 1.14$\times$ throughput, respectively.
The sampler still continues to refine unresolved positions in continuous space at every threshold.

We make three contributions to data-efficient conversion and semi-continuous generation.
\begin{itemize}

\item We demonstrate the first low-data conversion of a pretrained 7B AR LLM to blockwise continuous-state diffusion generation using approximately 1.1B additional training tokens. 

\item We develop joint endpoint and interior training that makes one AR-initialized predictor compatible with MASK inputs, continuous state feedback, and clean-token context, enabling semi-continuous generation within each active block.

\item At 1.5B and 7B, SC-dLLM achieves overall scores of 46.8 and 63.89 across seven benchmarks, outperforming Fast-dLLM v2 by 1.8 and 3.6 points, respectively.

\end{itemize}

\section{Related Work}

\paragraph{Continuous-state language generation.}
Diffusion-LM and SSD-LM generate through continuous word-embedding or simplex representations~\citep{li2022diffusion, han2023ssd}. Recent LangFlow, ELF, and RePlaid show that continuous-state models can reach strong language-generation quality under modern training recipes~\citep{chen2026langflow, hu2026elf, yang2026continuous}. Others learn a separate latent space~\citep{liang2026aurora}. Masked Language Flow Models and $x$-Prediction Flow introduce continuous states into pretrained masked diffusion models~\citep{azangulov2026masked, wang2026masked}, while EvoToken-DLM trains on soft-token trajectories from such models~\citep{zhong2026beyond}. DMax adapts a pretrained masked dLLM with on-policy training and uses soft states interpolated between mask and predicted token embeddings during decoding~\citep{chen2026dmax}. SC-dLLM trains AR weights on analytically sampled continuous states between mask and clean-token embeddings, with shared times within blocks and separate times across blocks.

\paragraph{Conversion from AR models.}
DiffuGPT and DiffuLLaMA establish AR-to-diffusion adaptation through continued training~\citep{gong2025scaling}. Fast-dLLM v2 converts AR models to discrete block diffusion with approximately 1B tokens~\citep{wu2026fast}. FLUID and OPDLM address causal alignment and on-policy training in related conversion settings~\citep{ma2026ar, su2026data}. For dLLM post-training, dOPSD uses later states of the model's own denoising trajectory to supervise earlier predictions~\citep{dat2026dopsd}. Continuous or hybrid AR-based precedents operate at a different budget or generation granularity. TESS 2 uses full-sequence simplex diffusion and approximately 45B adaptation tokens~\citep{tae2025tess}. CADD couples discrete diffusion to continuous latents and reports 65B training tokens for its code-generation setting~\citep{zheng2026continuously}. PlaidQ repurposes a pretrained AR backbone as a bidirectional continuous denoiser for parallel code completion and distills its denoising trajectory to few or one step~\citep{peng2026distilled}. L2D adds a separate continuous diffusion path for iterative next-token prediction while keeping the AR backbone frozen~\citep{cetin2025large}. At 7B, SC-dLLM converts the backbone and its vocabulary head for continuous generation within blocks using approximately 1.1B additional training tokens, excluding inherited AR pretraining.

Diffusion forcing trains causal sequence models with independently sampled noise levels along the sequence~\citep{chen2024diffusion}. SC-dLLM applies this principle to blocks, sharing times within blocks and conditioning on noisy preceding blocks for same-position token reconstruction.
\paragraph{Parallel decoding.}
dParallel distills masked dLLMs to reach high confidence at multiple positions earlier~\citep{chen2026dparallel}. dMoE aligns expert routing with block-parallel decoding by sharing expert selection within a block~\citep{feng2026dmoe}.
EB-Sampler uses an entropy budget for parallel unmasking~\cite{ben2026accelerated}, and APD uses an auxiliary AR model to adapt the number of tokens sampled together~\cite{israel2026accelerating}.
Learn2PD learns a filter that predicts whether a position's current prediction will match the final output~\cite{bao2026learning}.

\section{Method}
\label{sec:method}

\begin{figure}[htbp]
    \centering
    \includegraphics[width=\linewidth]{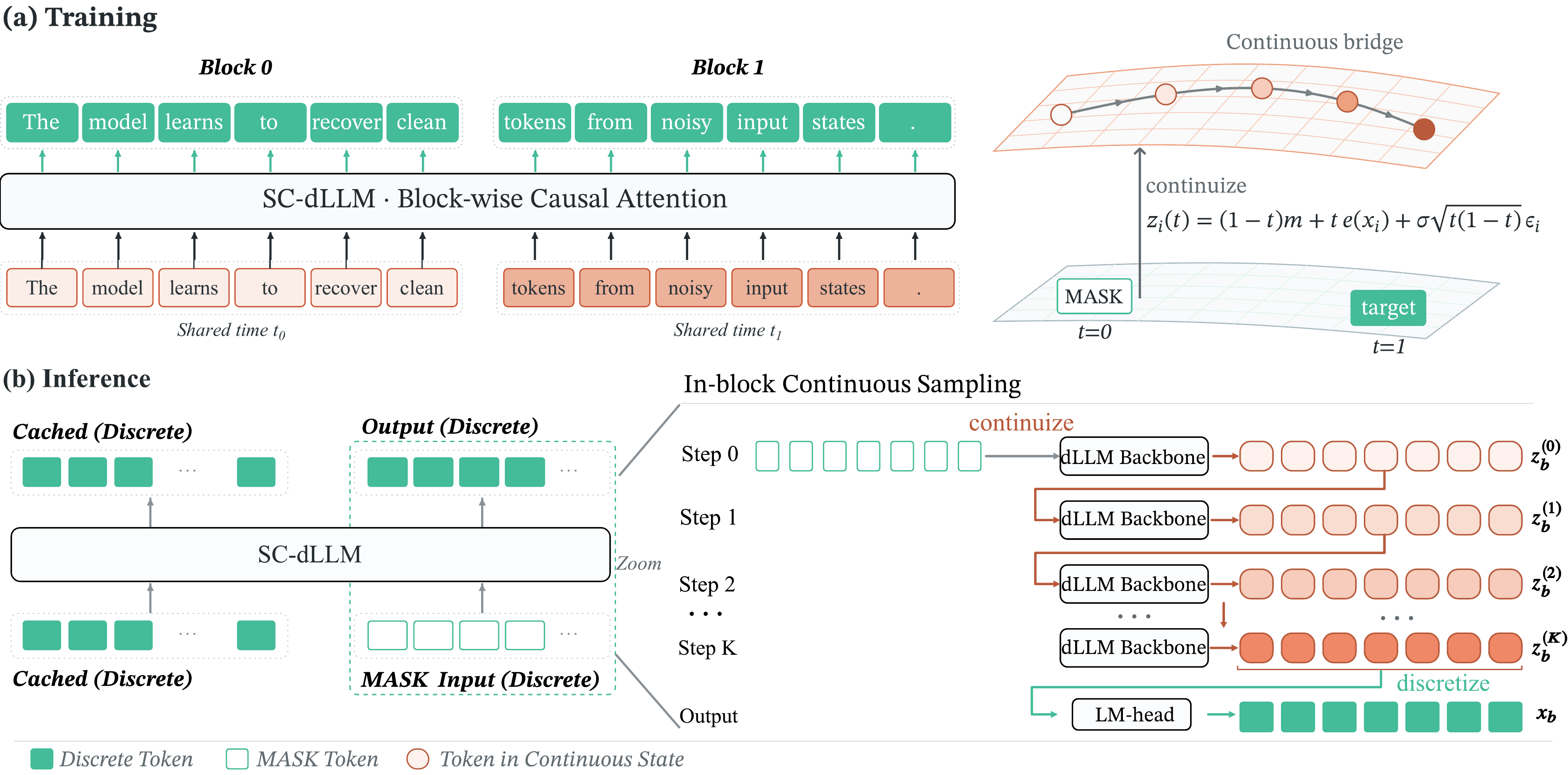}
    \caption{\textbf{Training and generation in SC-dLLM.} (a) Training uses same-position reconstruction, a shared time within each block, and noisy preceding blocks. (b) Cached discrete context conditions the active block's evolution from masks through continuous states to tokens. The LM head is drawn at the output and applied at every denoising step. Section~\ref{sec:sc-generation} and Appendix~\ref{app:sampling-details} give the generation procedure, including position-wise early commitment and block-boundary cache updates.}
    \label{fig:method-overview}
\end{figure}

SC-dLLM converts a pretrained AR model into a blockwise generator (Figure~\ref{fig:method-overview}). Each active block starts from masks, evolves through continuous states, and yields discrete tokens. Training adapts the AR backbone to these states while retaining its vocabulary prediction objective. During generation, token predictions guide the continuous updates and determine when positions are committed.

\subsection{Continuous States and Token Prediction}
\label{sec:bridge-framework}

\paragraph{Diagnosing the conversion problem.}
Two direct-conversion experiments motivate our formulation. First, adapting Qwen2.5-1.5B with Gaussian-start LangFlow improves noisy-token reconstruction, yet both tested variants produce neither a closing reasoning tag nor a boxed answer on any of 16 held-out prompts, including at 16, 32, and 64 denoising steps (Appendix~\ref{app:langflow-results}). Second, starting from a masked predictor is insufficient on its own: continuing Fast-dLLM v2 with MLFM for 1.1B additional training tokens yields only 8.10\% and 7.03\% pass@1 on HumanEval Plus and MBPP Plus, respectively (Table~\ref{tab:direct-combination}). These experiments expose the central compatibility requirement: the same predictor must initiate generation from MASK, consume evolving continuous states, and use clean tokens as context. SC-dLLM learns these behaviors together through joint endpoint reconstruction and continuous interior denoising.

\paragraph{Blockwise formulation.}
Let $x=(x_1,\ldots,x_L)$ be a token sequence, partitioned into contiguous blocks $\mathcal{B}_1,\ldots,\mathcal{B}_M$ of size $B$.
We generate blocks from left to right, conditioning each block on the completed prefix $x_{<\mathcal{B}_b}$, with bidirectional attention inside the current block.
We adopt the blockwise attention and complementary endpoint training layout of Fast-dLLM v2~\citep{wu2026fast}. Interior training uses noisy preceding blocks, following diffusion forcing~\citep{chen2024diffusion}.
Only unresolved positions in the active block evolve continuously.
Let $\mathcal{V}$ denote the model vocabulary, including the special mask token, and let $E\in\mathbb{R}^{|\mathcal{V}|\times d}$ be the token embedding matrix.
We write $e(x_i)=E_{x_i}$ and $m=E_{\texttt{[MASK]}}$ for clean-token and mask embeddings, respectively.

\paragraph{From endpoints to continuous states.}
We use a deterministic MASK start with stochastic interior refinement. Initial noise affects continuous-generation trajectories and sample diversity~\citep{vaina2023diffusion}. Continuous endpoint reconstruction trains prediction from MASK, while interior denoising teaches recovery from perturbed states.
We adopt the mask-to-clean Brownian-bridge marginal introduced by \citep{azangulov2026masked} in Masked Language Flow Models and adapt it to AR-initialized blockwise generation by sharing a corruption time among the eligible response positions within each training block and using separate times across blocks.
For each response position $i$, we define a noisy bridge from the mask embedding to its clean token embedding:
\begin{equation}
    z_i(t_i)=(1-t_i)m+t_i e(x_i)
    +\sigma\sqrt{t_i(1-t_i)}\,\epsilon_i,
    \qquad \epsilon_i\sim\mathcal{N}(0,I_d),\quad t_i\in[0,1].
    \label{eq:sc-bridge}
\end{equation}
Here, $\sigma$ controls the noise scale in the bridge interior. During interior training, eligible response positions $i\in\mathcal{B}_b$ share $t_i=t_b$, with independently sampled Gaussian perturbations $\epsilon_i$.
The exact endpoints $z_i(0)=m$ and $z_i(1)=e(x_i)$ place the generation start at the mask embedding and completed tokens at their clean embeddings, as shown in Figure~\ref{fig:method-overview}(a).
Training samples bridge states analytically from dataset tokens. Section~\ref{sec:sc-generation} gives the stochastic generation dynamics.
Section~\ref{sec:continuous-state-analysis} examines the role of interior noise through ablations and trajectory measurements.

\paragraph{Time conditioning and token prediction.}
The model receives $z_i(t_i)+a_\phi(t_i)$ at position $i$, with a time-dependent input residual gated to vanish at both mask and clean-token endpoints:
\begin{equation}
    a_\phi(t)=
    \begin{cases}
        4t(1-t)\,f_\phi\!\left(\gamma(t)\right), & 0<t<1,\\
        0, & t\in\{0,1\},
    \end{cases}
    \qquad
    \gamma(t)=\log\!\frac{\sigma^2(1-t)}{t}.
    \label{eq:sc-time}
\end{equation}
Here, $f_\phi:\mathbb{R}\rightarrow\mathbb{R}^d$ maps the interior corruption level to a conditioning vector.
The gate makes the residual zero at both endpoints, so the model receives the original mask or clean-token embedding there and a time-conditioned input in the interior.
The mapping's parameterization is given in Appendix~\ref{app:implementation-details}.
Let $\mathcal{C}_{<b}$ denote the visible history, supplied by noisy preceding blocks during interior training and completed discrete tokens during generation. Given the current block states $Z_b$ and times $\mathbf{t}_b$, the model predicts a vocabulary distribution over all tokens, including MASK:
\begin{equation}
    q_{\theta,i}(v)=p_\theta\!\left(x_i=v\mid
    \mathcal{C}_{<b},Z_b,\mathbf{t}_b\right),
    \qquad i\in\mathcal{B}_b,\quad v\in\mathcal{V},
    \label{eq:sc-posterior}
\end{equation}
where $\theta$ includes the time-conditioning parameters $\phi$.
The output at position $i$ predicts $x_i$ itself, with no next-token shift.
\citep{fu2025efficient} show that removing token shift improves average accuracy in Efficient-DLM's discrete block-diffusion conversion setting.
In SC-dLLM, it aligns bridge states with their token posteriors and clean-endpoint estimates used for continuous generation.

\subsection{Progressive Adaptation to Continuous Inputs}
\label{sec:curriculum}

A short continuous endpoint initialization prepares same-position blockwise prediction before the backbone learns token reconstruction from continuously corrupted inputs (Figure~\ref{fig:method-overview}(a)).

\paragraph{A common reconstruction objective.}
For a sampled training batch, let $\mathcal{S}$ index the response targets across its corrupted views.
Both stages minimize same-position token cross-entropy,
\begin{equation}
    \mathcal{L}_{\mathrm{rec}}(\theta)
    =\mathbb{E}\!\left[
        -\frac{1}{|\mathcal{S}|}\sum_{i\in\mathcal{S}}
        \log q_{\theta,i}(x_i)
    \right].
    \label{eq:sc-reconstruction}
\end{equation}
The expectation is over training batches and the chosen corruption distribution.
At every noise level, the target is the original token.
This use of cross-entropy is consistent with the Bregman-divergence flow-matching formulation of LangFlow introduced by \citep{chen2026langflow}.

Appendix~\ref{app:implementation-details} details the blockwise attention and response-target loss masking.

\paragraph{Stage I: continuous endpoint initialization.}
This stage trains at the two endpoints of the continuous process. Using the complementary masking layout, it reconstructs masked response tokens ($t_i=0$) from visible tokens ($t_i=1$) and the completed prefix. The two views supervise every response token under the same-position rule in Equation~\ref{eq:sc-posterior}. The main adaptation subsequently introduces interior states while retaining continuous endpoint updates in its training mixture.

\paragraph{Stage II: blockwise interior denoising.}
We then mix continuous endpoint updates with interior updates.
Each interior update replaces all eligible response positions with bridge states and supervises their original tokens.
We sample a time for each block and share it among that block's eligible response positions, with independent Gaussian perturbations across positions.
Different blocks can therefore have different corruption levels, and each block predicts its targets using noisy preceding blocks. Continuous endpoint updates separately expose the model to visible clean tokens, the context available after positions are committed during generation. Both corruption branches supervise the original tokens through the same vocabulary head. Training updates this head and the AR backbone so that their predictions can be conditioned on both endpoint and interior states.

For the two objectives, let $\mathcal R(x)$ be the eligible response positions and let $M\subseteq\mathcal R(x)$ be an endpoint mask drawn from $\mathcal P_M$. The complementary view masks $\bar M=\mathcal R(x)\setminus M$. Write $Z^{(A)}$ for a view with mask embeddings at $A$ and clean embeddings elsewhere, and $\mathbf t^{(A)}$ for its endpoint times. Then
\begin{align}
\mathcal L_{\mathrm{end}}
&=\mathbb E_{x\sim\mathcal D,\,M\sim\mathcal P_M}
\left[-\frac{1}{|\mathcal R(x)|}
\sum_{A\in\{M,\bar M\}}\sum_{i\in A}
\log q_{\theta,i}(x_i;Z^{(A)},\mathbf t^{(A)})\right],
\label{eq:sc-end-loss}\\
\mathcal L_{\mathrm{DF}}
&=\mathbb E_{x\sim\mathcal D,\,\{\gamma_b\}\sim\mathcal P_\gamma,\,\{\epsilon_i\}\sim\mathcal N(0,I_d)}
\left[-\frac{1}{|\mathcal R(x)|}\sum_{i\in\mathcal R(x)}
\log q_{\theta,i}(x_i;Z(\mathbf t,\boldsymbol\epsilon),\mathbf t)\right].
\label{eq:sc-interior-loss}
\end{align}
The shorthand $q_{\theta,i}(x_i;Z,\mathbf t)$ uses the history and attention layout of Equation~\ref{eq:sc-posterior}. In the interior objective, $t_i=g(\gamma_b)$ is shared within block $b$, and $Z$ follows Equation~\ref{eq:sc-bridge}. Both losses average over response targets, excluding prompts and padding.
At step $s$, branch sampling gives the objective
\begin{equation}
    \mathcal{L}_s
    =(1-\lambda_s)\mathcal{L}_{\mathrm{end}}
    +\lambda_s\mathcal{L}_{\mathrm{DF}}.
    \label{eq:sc-curriculum}
\end{equation}
The schedule starts with continuous endpoint initialization and subsequently mixes endpoint and interior updates.
Together, the branches cover continuous inputs and clean-token context used during generation (Section~\ref{sec:sc-generation}).
Corruption distributions and schedules appear in Appendices~\ref{app:implementation-details} and~\ref{app:continuation-details}.

\begin{algorithm}[!t]
\caption{AR-to-semi-continuous adaptation}
\label{alg:sc-training}
\begin{algorithmic}[1]
\Require AR parameters $\theta_{\mathrm{AR}}$, data $\mathcal D$, updates $H$, schedule $\{\lambda_s\}$, noise scale $\sigma$
\Ensure Adapted parameters $\theta$ (including $E$ and $\phi$)
\State $\theta \gets \Call{Initialize}{\theta_{\mathrm{AR}}}$, with zero output projection in $f_\phi$
\For{$s=1,\ldots,H$}
  \State $x\sim\mathcal D$, $\mathcal R\gets\Call{ResponseTargets}{x}$ \Comment{Exclude prompt and padding}
  \State $h\sim\operatorname{Bernoulli}(\lambda_s)$ \Comment{$\lambda_s=0$ during initialization}
  \If{$h=0$} \Comment{Continuous endpoint update}
    \State $M\sim\mathcal P_M$, $\bar M\gets\mathcal R\setminus M$
    \For{$A\in\{M,\bar M\}$}
      \State $(Z^{(A)},\mathbf t^{(A)})\gets\Call{EndpointView}{x,A}$ \Comment{Mask $A$, keep visible tokens clean}
    \EndFor
    \State $\widehat{\mathcal L}\gets-\dfrac{1}{|\mathcal R|}\displaystyle\sum_{A\in\{M,\bar M\}}\sum_{i\in A}\log q_{\theta,i}(x_i;Z^{(A)},\mathbf t^{(A)})$
  \Else \Comment{Blockwise interior update}
    \State $(Z,\mathbf t)\gets\Call{ContextInputs}{x}$ \Comment{Visible context and padding}
    \For{each block $\mathcal B_b$}
      \State $\gamma_b\sim\mathcal P_\gamma$, $t_b\gets g(\gamma_b)$
      \For{$i\in\mathcal B_b\cap\mathcal R$}
        \State $\epsilon_i\sim\mathcal N(0,I_d)$, $t_i\gets t_b$
        \State $z_i\gets(1-t_i)m+t_iE_{x_i}+\sigma\sqrt{t_i(1-t_i)}\epsilon_i$
      \EndFor
    \EndFor
    \State $\widehat{\mathcal L}\gets-\dfrac{1}{|\mathcal R|}\displaystyle\sum_{i\in\mathcal R}\log q_{\theta,i}(x_i;Z,\mathbf t)$ \Comment{Noisy preceding blocks}
  \EndIf
  \State $\theta\gets\Call{OptimizerStep}{\theta,\nabla_\theta\widehat{\mathcal L}}$
\EndFor
\State \Return $\theta$
\end{algorithmic}
\end{algorithm}

\subsection{Semi-Continuous Blockwise Generation}
\label{sec:sc-generation}

At inference, each new block starts with exact mask embeddings at unknown positions and clean embeddings at any prompt positions.
Within the active block, unresolved states evolve along the bridge and high-confidence predictions are committed to tokens (Figure~\ref{fig:method-overview}(b)).
Unresolved positions being refined together share a single time value with $\rho=1.0$, matching the block-shared time parameterization in interior training. Prompt and committed positions remain at $t_i=1$, and future sub-blocks stay masked until activated.
Appendix~\ref{app:sampling-details} provides the time schedule, blockwise execution, cache updates, and confidence-based stopping rules.

\paragraph{Continuous generation.}
At each denoising step, the model's vocabulary distribution defines an estimated clean embedding
$\hat{e}_i=\sum_{v\in\mathcal{V}}q_{\theta,i}(v)E_v$.
For a position at bridge time $0\le t_i<1$, stochastic generation evolves its continuous state according to the following differential equation:
\begin{equation}
    \mathrm{d}z_i
    =\frac{\hat{e}_i-z_i}{1-t_i}\,\mathrm{d}t_i
    +\sigma\,\mathrm{d}W_i(t_i),
    \label{eq:sc-dynamics}
\end{equation}
where $W_i$ is a standard Brownian motion and the endpoint estimate is recomputed from the current block states.
The drift moves the state toward the predicted clean embedding, while the stochastic term retains the Brownian-bridge formulation.
We simulate this process with finite Gaussian bridge transitions, holding the predicted endpoint fixed within each update (Appendix~\ref{app:sampling-details}).
The state carries information between denoising steps, while Gaussian perturbations can move it beyond probability-weighted mixtures of token embeddings.
Starting this process from the mask endpoint gives the continuize operation shown for SC-dLLM in Figure~\ref{fig:intro-overview} and Figure~\ref{fig:method-overview}(b).

\paragraph{Confidence-based early commitment.}
Confidence-based early commitment stops generation of a position once its token prediction is sufficiently certain~\citep{azangulov2026masked, wu2026fast}.
In discrete masked decoding, confidence selects which masks become tokens. Here it determines when a continuous trajectory can end before reaching the bridge endpoint.
The committed token provides clean context, while unresolved positions carry their continuous states into the next denoising step.
For the unresolved positions $\mathcal{U}$ in the active sub-block, we choose the most probable non-mask token and its confidence from the same vocabulary distribution computed at the current continuous state,
\begin{equation}
    \hat{x}_i=\arg\max_{v\ne\texttt{[MASK]}}q_{\theta,i}(v),
    \qquad c_i=q_{\theta,i}(\hat{x}_i).
    \label{eq:sc-commitment}
\end{equation}
Positions with $c_i\ge\tau$ are committed in parallel, setting their states to $e(\hat{x}_i)$ and their bridge time to $1$.
Before the final scheduled denoising step, positions that remain unresolved advance to the next denoising time step, including when none reaches the threshold. This continuous update uses the same model prediction as the confidence test.
Once all positions in the active sub-block are committed, its remaining scheduled denoising steps are skipped.
Each sub-block uses at most 32 denoising steps.
At the final step, any positions still unresolved are forcibly committed to the non-mask argmax from that denoising step, setting $z_i=e(\hat{x}_i)$ and $t_i=1$ regardless of confidence. This terminal step requires no additional forward pass.
Committed positions retain their clean embeddings as context for all subsequent Transformer forward passes over positions in the current block.

\linespread{1.04}\selectfont
\setlength{\parskip}{0.70\baselineskip}
\section{Experiments}
\label{sec:experiments}

We evaluate task quality and conversion cost, use ablations to examine continuous refinement, and connect commitment dynamics to measured generation throughput on a single H200 GPU.

\begin{table}[!htbp]
    \centering
    \footnotesize
    \setlength{\tabcolsep}{1.2pt}
    \renewcommand{\arraystretch}{1.15}
    \caption{\textbf{Downstream results at 1B and 7B+ scales.} Published baselines follow Fast-dLLM v2~\citep{wu2026fast}. Qwen2.5-FT, Fast-dLLM v2-FT, and SC-dLLM are our results. MLFM's GSM8K score ($\dagger$) uses its source protocol~\citep{azangulov2026masked}. Base and Plus are original and extended EvalPlus tests. Scores are percentages ($\uparrow$). SC-dLLM task scores show means over three seeds with standard deviations in subscripts (Appendix~\ref{app:scoring-details}). Avg. equally weights the nine task columns. Bold and underline mark the highest and second-highest available averages per scale.}
    \label{tab:main-results}
    \begin{tabular*}{\linewidth}{@{\extracolsep{\fill}}l*{11}{c}@{}}
        \hline
        \multirow{2}{*}{\textbf{Model}} & \multirow{2}{*}{\textbf{\#Params}} & \multicolumn{2}{c}{\textbf{HumanEval}} & \multicolumn{2}{c}{\textbf{MBPP}} & \multirow{2}{*}{\textbf{GSM8K}} & \multirow{2}{*}{\textbf{MATH}} & \multirow{2}{*}{\textbf{IFEval}} & \multirow{2}{*}{\textbf{MMLU}} & \multirow{2}{*}{\textbf{GPQA}} & \multirow{2}{*}{\textbf{Avg.}} \\
        \cline{3-6}
        & & Base & Plus & Base & Plus & & & & & & \\
        \hline
        \multicolumn{12}{c}{\textbf{1B-scale Models}} \\
        \hline
        LlaMA-3.2 & 1.2B & 34.1 & 31.1 & 34.1 & 29.4 & 43.0 & 23.8 & 58.9 & 44.4 & 24.1 & 35.9 \\
        SmolLM 2 & 1.7B & 34.1 & 28.7 & 50.6 & 46.0 & 47.7 & 21.1 & 55.1 & 49.1 & 29.2 & 40.2 \\
        Qwen2.5-1.5B & 1.5B & 42.1 & 37.2 & 48.1 & 41.3 & 57.0 & 46.8 & 41.2 & 54.6 & 30.6 & 44.3 \\
        Qwen2.5-1.5B-FT & 1.5B & 39.4 & 35.3 & 51.4 & 46.8 & 58.4 & 42.8 & 40.8 & 57.7 & 29.8 & 44.7 \\
        Fast-dLLM v2 & 1.5B & 43.9 & 40.2 & 50.0 & 41.3 & 62.0 & 38.1 & 47.0 & 55.1 & 27.7 & 45.0 \\
        Fast-dLLM v2-FT & 1.5B & 44.2 & 39.8 & 48.6 & 40.2 & 64.2 & 38.6 & 49.2 & 55.2 & 27.3 & \underline{45.3} \\
        MLFM & 1.35B & -- & -- & -- & -- & 31.2$^{\dagger}$ & -- & -- & -- & -- & -- \\
        \textbf{SC-dLLM (ours)} & 1.5B & 46.3\tiny$_{1.2}$ & 41.5\tiny$_{0.9}$ & 48.7\tiny$_{0.3}$ & 41.7\tiny$_{0.5}$ & 68.2\tiny$_{0.3}$ & 39.4\tiny$_{0.2}$ & 52.7\tiny$_{0.8}$ & 54.1\tiny$_{0}$ & 29.0\tiny$_{0}$ & \textbf{46.8}\tiny$_{.3}$ \\
        \hline
        \multicolumn{12}{c}{\textbf{7B+ Models}} \\
        \hline
        LLaDA & 8B & 35.4 & 31.7 & 31.5 & 28.6 & 78.6 & 26.6 & 59.9 & 65.5 & 31.8 & 43.3 \\
        LLaDA-1.5 & 8B & 52.4 & -- & 42.8 & -- & 83.3 & 42.6 & 58.2 & 66.0 & 36.9 & -- \\
        LLaDA-MoE & 7B & 61.6 & -- & 70.0 & -- & 82.4 & 58.7 & 59.3 & 67.2 & -- & -- \\
        Dream & 7B & 57.9 & 53.7 & 68.3 & 56.1 & 81.0 & 39.2 & 62.5 & 67.0 & 33.0 & 57.6 \\
        Qwen2.5-7B & 7B & 51.2 & 47.6 & 57.7 & 49.5 & 71.4 & 73.3 & 70.8 & 68.7 & 33.5 & 58.2 \\
        Qwen2.5-7B-FT & 7B & 53.5 & 50.2 & 59.1 & 52.2 & 82.9 & 69.3 & 70.2 & 67.8 & 32.7 & 59.8 \\
        Fast-dLLM v2 & 7B & 63.4 & 58.5 & 63.0 & 52.3 & 83.7 & 61.6 & 61.4 & 66.6 & 31.9 & 60.3 \\
        Fast-dLLM v2-FT & 7B & 65.7 & 60.2 & 66.2 & 55.9 & 82.5 & 57.3 & 62.7 & 67.4 & 30.8 & \underline{61.0} \\
        \textbf{SC-dLLM (ours)} & 7B & 71.3\tiny$_{0.7}$ & 64.8\tiny$_{1.2}$ & 69.3\tiny$_{1.2}$ & 59.6\tiny$_{1.1}$ & 83.3\tiny$_{0.4}$ & 61.1\tiny$_{0.2}$ & 64.3\tiny$_{0.9}$ & 69.6\tiny$_{0}$ & 31.7\tiny$_{0}$ & \textbf{63.89}\tiny$_{.3}$ \\
        \hline
    \end{tabular*}
\end{table}

\subsection{Experimental Setup}
\label{sec:experimental-setup}

\paragraph{Model and conversion data.}
Both scales start from Qwen2.5-Instruct~\citep{qwen2.5} and retain its tokenizer. Conversion uses about 1.1B non-padding token exposures beyond AR pretraining, including Nemotron SFT math and code~\citep{bercovich2025llama} (Appendix~\ref{app:training-details}). The reconstruction loss excludes prompt and padding tokens.

\paragraph{Implementation Details.}
The 7B model trains on 2,048-token sequences with AdamW ($1\times10^{-5}$, 500 warmup updates), using 256 original rows per update on four H200 GPUs, FP32 parameters and optimizer states, BF16 forward computation, and gradient checkpointing.
After continuous endpoint initialization, training uses block-shared times and noisy preceding blocks with $\sigma=0.2$ (Section~\ref{sec:curriculum}).
Generation uses finite Gaussian bridge transitions with 32-token blocks, 8-token sub-blocks, a shared clock with $\rho=1.0$, and up to 32 denoising steps per sub-block.
Appendices~\ref{app:implementation-details}, \ref{app:sampling-details}, and \ref{app:evaluation-panels} give further implementation, sampling, and evaluation settings.

\paragraph{Comparisons and evaluation scope.}
Qwen2.5-Instruct and Fast-dLLM v2~\citep{wu2026fast} provide the AR and discrete block-diffusion references. Qwen2.5-FT retains the AR objective, while Fast-dLLM v2-FT uses the same Qwen initialization and conversion data for discrete block diffusion with a matched 1.1B-token budget. Table~\ref{tab:main-results} groups published baselines by scale and evaluates SC-dLLM under the Fast-dLLM v2 protocol with $\tau=1.0$ for generation. Appendix~\ref{app:inference-interventions} reports fixed-weight sampler comparisons.

\subsection{Downstream Performance}
\label{sec:downstream-performance}

Table~\ref{tab:main-results} covers mathematical reasoning on GSM8K~\citep{cobbe2021training} and MATH~\citep{hendrycks2021measuring}, code generation on HumanEval~\citep{chen2021evaluating} and MBPP~\citep{austin2021program}, instruction following on IFEval~\citep{zhou2023instruction}, and knowledge-intensive question answering on MMLU~\citep{hendrycks2020measuring} and GPQA~\citep{rein2023gpqa}.
Base and Plus denote original and extended EvalPlus tests on the same generated code~\citep{liu2023your}.
Metrics are answer accuracy for mathematics, pass@1 for code, prompt-level strict accuracy for IFEval, and accuracy for MMLU and GPQA.
Appendix~\ref{app:scoring-details} provides scoring and aggregation details, and Appendix~\ref{app:qualitative-examples} shows paired examples from the official evaluation dataset.
The average equally weights the nine scores, with Base and Plus counted separately.
MLFM~\citep{azangulov2026masked} adapts a pretrained masked diffusion model to continuous-state generation.
ELF reports translation and summarization~\citep{hu2026elf}, while LangFlow reports perplexity and zero-shot corpus transfer~\citep{chen2026langflow}.

SC-dLLM outperforms the AR initializers, AR fine-tuning controls, Fast-dLLM v2, and Fast-dLLM v2-FT in overall score. At 1.5B, its average of 46.8 exceeds Fast-dLLM v2 by 1.8 percentage points. At 7B, its average of 63.89 improves on Fast-dLLM v2 by 3.6 points. The gains over Fast-dLLM v2-FT extend to all nine task scores at 7B and eight of the nine scores at 1.5B.

Code generation shows the most consistent gains. Both SC-dLLM scales improve all four code scores over their AR initializers. At 7B, HumanEval Base and Plus reach 71.3 and 64.8, improving on Fast-dLLM v2 by 7.9 and 6.3 percentage points. MBPP Base and Plus reach 69.3 and 59.6, gains of 6.3 and 7.3 points. The gains also extend to both fine-tuning controls. In particular, the comparison with Fast-dLLM v2-FT tests the complete semi-continuous adaptation against discrete block-diffusion training with matched initialization, data, and token budget. Section~\ref{sec:continuous-state-analysis} then examines which parts of the continuous training and generation process contribute to these gains.

\subsection{Training Tokens and Downstream Performance}
\label{sec:conversion-budget}

Figure~\ref{fig:conversion-budget} compares HumanEval Base accuracy and training-token budgets for the 7B+ models. SC-dLLM uses approximately 1.1B additional non-padding tokens, the same budget as Qwen2.5-FT and Fast-dLLM v2-FT, while Qwen2.5-7B uses no additional training. Reported budgets are 1.31B tokens for Fast-dLLM v2~\citep{wu2026fast}, 580B for Dream~\citep{ye2025dream}, 2.3T for LLaDA~\citep{nie2026large}, and 21T for LLaDA-MoE~\citep{zhu2025llada}. LLaDA-1.5 builds on LLaDA's 2.3T-token base~\citep{zhu2026llada}.
SC-dLLM reaches 71.3 on HumanEval Base with this 1.1B-token conversion budget, outperforming Fast-dLLM v2 at 63.4, Fast-dLLM v2-FT at 65.7, and Qwen2.5-FT at 53.5.

\begin{figure}[!htbp]
    \centering
    \begin{minipage}[t]{0.485\linewidth}
    \centering\vspace{0pt}
      \begin{tikzpicture}
        \begin{axis}[
          scale only axis, width=4.50cm, height=4.15cm,
          xmin=-0.15, xmax=4.50, ymin=32, ymax=75,
          xtick={0,0.3010,1.0414,2.0043,3.0004,4.0000},
          xticklabels={0,1,10,100,1k,10k},
          ytick={35,45,55,65},
          axis lines=left,
          ymajorgrids, grid style={gray!18},
          xlabel={Additional training tokens (B)},
          ylabel={HumanEval Base (\%)},
          label style={font=\scriptsize}, tick label style={font=\scriptsize},
          clip=false]
          \addplot[only marks, mark=triangle*, mark size=3.5pt, color=blue!55!black] coordinates {(3.3619,35.4) (3.3619,52.4) (4.3222,61.6) (2.7642,57.9)};
          \addplot[only marks, mark=o, mark size=3.5pt, color=gray!65!black] coordinates {(0,51.2)};
          \addplot[only marks, mark=*, mark size=3.5pt, color=gray!65!black] coordinates {(0.3222,53.5)};
          \addplot[only marks, mark=diamond*, mark size=3.5pt, color=gray!70!black] coordinates {(0.3636,63.4)};
          \addplot[only marks, mark=square*, mark size=3pt, color=gray!70!black] coordinates {(0.3222,65.7)};
          \node[anchor=south west, font=\tiny] at (axis cs:0.3222,65.7) {Fast-dLLM v2-FT};
          \node[star, star points=5, star point ratio=2.25, minimum size=7pt,
                inner sep=0pt, draw=SCOrange!70!black, fill=SCOrange]
                at (axis cs:0.3222,71.3) {};
          \node[anchor=south west, font=\tiny\bfseries, text=SCOrange!65!black] at (axis cs:0.3222,71.3) {SC-dLLM};
          \node[anchor=north west, font=\tiny, text=gray!70!black] at (axis cs:0.3636,63.4) {Fast-dLLM v2};
          \node[anchor=north west, font=\tiny] at (axis cs:0,51.2) {Qwen2.5};
          \node[anchor=south west, font=\tiny] at (axis cs:0.3222,53.5) {Qwen2.5-FT};
          \node[anchor=south east, font=\tiny] at (axis cs:2.7642,57.9) {Dream};
          \node[anchor=north east, font=\tiny] at (axis cs:3.3619,35.4) {LLaDA};
          \node[anchor=north east, font=\tiny] at (axis cs:3.3619,52.4) {LLaDA-1.5};
          \node[anchor=south east, font=\tiny] at (axis cs:4.3222,61.6) {LLaDA-MoE};
        \end{axis}
      \end{tikzpicture}
      \captionof{figure}{\textbf{Training tokens and code accuracy.} SC-dLLM reaches 71.3 on HumanEval Base with 1.1B additional training tokens. The horizontal coordinate is $\log_{10}(1+T)$, with ticks showing $T$ in billions. Budgets exclude inherited AR pretraining and include pretraining for diffusion models trained from scratch. Qwen2.5 appears at zero additional training tokens.}
      \label{fig:conversion-budget}
    \end{minipage}\hfill
    \begin{minipage}[t]{0.485\linewidth}
    \centering\vspace{0pt}
    \begin{tikzpicture}
\begin{axis}[
  name=thresholdscore,scale only axis,width=3.85cm,height=4.15cm,
  xmin=.27,xmax=1.03,ymin=0,ymax=100,
  xtick={.3,.5,.7,.9,1},xticklabels={.3,.5,.7,.9,1.0},
  ytick={0,20,40,60,80,100},
  axis y line*=left,axis x line*=bottom,axis line style={black!75},
  ymajorgrids,grid style={gray!14},
  xlabel={Confidence threshold $\tau$},ylabel={Score (\%)},
  label style={font=\scriptsize},tick label style={font=\tiny},
  legend to name=thresholdtasks,legend columns=3,
  legend style={font=\tiny,draw=gray!30,inner sep=2pt,cells={anchor=west}}]
\draw[gray!45,densely dotted,line width=.6pt] (axis cs:.9,0)--(axis cs:.9,100);
\addplot[AccRed,line width=.9pt,mark=*,mark size=1.35pt]
  table[x=tau,y=sc_score,col sep=comma]{Figures/data/speed_humaneval.csv};
\addlegendentry{HE+}
\addplot[TpBlue,line width=.9pt,mark=*,mark size=1.35pt]
  table[x=tau,y=sc_score,col sep=comma]{Figures/data/speed_mbpp.csv};
\addlegendentry{MBPP+}
\addplot[TaskGreen,line width=.9pt,mark=*,mark size=1.35pt]
  table[x=tau,y=sc_score,col sep=comma]{Figures/data/speed_gsm8k.csv};
\addlegendentry{GSM8K}
\end{axis}
\begin{axis}[
  at={(thresholdscore.south west)},anchor=south west,
  scale only axis,width=3.85cm,height=4.15cm,
  xmin=.27,xmax=1.03,ymin=0,ymax=2200,
  ytick={0,500,1000,1500,2000},scaled y ticks=false,
  yticklabel style={font=\tiny,/pgf/number format/1000 sep={}},
  axis y line*=right,axis x line=none,axis line style={black!75},
  ylabel={Throughput (tokens/s)},label style={font=\scriptsize}]
\addplot[AccRed,line width=.9pt,dashed,mark=square*,mark size=1.2pt]
  table[x=tau,y=sc_tps,col sep=comma]{Figures/data/speed_humaneval.csv};
\addplot[TpBlue,line width=.9pt,dashed,mark=square*,mark size=1.2pt]
  table[x=tau,y=sc_tps,col sep=comma]{Figures/data/speed_mbpp.csv};
\addplot[TaskGreen,line width=.9pt,dashed,mark=square*,mark size=1.2pt]
  table[x=tau,y=sc_tps,col sep=comma]{Figures/data/speed_gsm8k.csv};
\end{axis}
\end{tikzpicture}
\par\vspace{1pt}\pgfplotslegendfromname{thresholdtasks}
    \captionof{figure}{\textbf{Threshold, quality, and throughput.} SC-dLLM 7B on one H200. Color identifies the task. Solid circles show scores (left axis), and dashed squares show tokens/s (right axis). The dotted line marks the threshold $\tau=0.9$.}
    \label{fig:threshold-performance}
    \end{minipage}
\end{figure}

\subsection{Continuous-State Learning and Refinement}
\label{sec:continuous-state-analysis}

\paragraph{Learning a predictor across endpoints and continuous states.}
The core of SC-dLLM is training the same predictor to handle MASK inputs, interior continuous states, and clean-token context. At 1.5B, continuous endpoint initialization adds 3.02 points to the average with a 1:1 endpoint:interior mixture. Increasing the fraction of interior updates from 1/4 to 3/4 raises the average from 44.59 to 46.42, and training with $\sigma=0.2$ improves it by 6.64 points over $\sigma=0$ (Appendix~\ref{sec:curriculum-experiments}). These results support establishing endpoint prediction and then learning to recover from continuous perturbations through joint training.

\paragraph{Using learned continuous states during generation.}
With weights fixed, continuous sampling improves the average over discrete sampling by 0.84--2.12 points across scales and thresholds. Removing inference noise lowers the average by 1.56 points at 1.5B and 1.23 points at 7B (Appendix~\ref{app:inference-interventions}). The interior noise is substantial: its accumulated norm reaches 5.68--16.12 times the candidate embedding norm and 5.86--7.21 times the nearest-token embedding distance in the measured mid-trajectory time bins (Appendix~\ref{app:noise-scale}). These fixed-weight comparisons connect the quality gains to the model's use of continuous intermediate states, which carry partial predictions between successive denoising steps and support recovery from perturbations before discrete commitment.

\begin{figure}[htbp]
\centering
\begin{minipage}{.485\linewidth}\centering
\begin{tikzpicture}
\begin{axis}[scale only axis,width=5.35cm,height=3.7cm,axis line style={black!75},grid=major,grid style={gray!14},label style={font=\scriptsize},tick label style={font=\tiny},title style={font=\small},xmin=0,xmax=32,ymin=0,ymax=102,xtick={0,8,16,24,32},ytick={0,25,50,75,100},xlabel={Denoising steps},ylabel={Committed tokens (\%)},]
\addplot[AccRed,line width=.9pt,solid,mark=*,mark size=1.1pt,mark repeat=4]
table[x=step,y=committed,col sep=comma]{Figures/data/commitment_humaneval_09.csv};
\addplot[AccRed,line width=.9pt,dashed,mark=square*,mark size=1.1pt,mark repeat=4]
table[x=step,y=committed,col sep=comma]{Figures/data/commitment_humaneval_10.csv};
\addplot[TpBlue,line width=.9pt,solid,mark=*,mark size=1.1pt,mark repeat=4]
table[x=step,y=committed,col sep=comma]{Figures/data/commitment_mbpp_09.csv};
\addplot[TpBlue,line width=.9pt,dashed,mark=square*,mark size=1.1pt,mark repeat=4]
table[x=step,y=committed,col sep=comma]{Figures/data/commitment_mbpp_10.csv};
\addplot[TaskGreen,line width=.9pt,solid,mark=*,mark size=1.1pt,mark repeat=4]
table[x=step,y=committed,col sep=comma]{Figures/data/commitment_gsm8k_09.csv};
\addplot[TaskGreen,line width=.9pt,dashed,mark=square*,mark size=1.1pt,mark repeat=4]
table[x=step,y=committed,col sep=comma]{Figures/data/commitment_gsm8k_10.csv};
\end{axis}
\end{tikzpicture}
\end{minipage}
\hfill
\begin{minipage}{.485\linewidth}\centering
\begin{tikzpicture}
\begin{axis}[scale only axis,width=5.35cm,height=3.7cm,axis line style={black!75},grid=major,grid style={gray!14},label style={font=\scriptsize},tick label style={font=\tiny},title style={font=\small},xmin=-31,xmax=0,ymin=0,ymax=102,xtick={-30,-20,-10,0},ytick={0,25,50,75,100},xlabel={Step relative to commitment},ylabel={Final-token agreement (\%)},]
\addplot[AccRed,line width=.9pt,solid,mark=*,mark size=1.1pt,mark repeat=4]
table[x=step,y=mean,col sep=comma]{Figures/data/aligned_final_token_agreement_humaneval_09.csv};
\addplot[AccRed,line width=.9pt,dashed,mark=square*,mark size=1.1pt,mark repeat=4]
table[x=step,y=mean,col sep=comma]{Figures/data/aligned_final_token_agreement_humaneval_10.csv};
\addplot[TpBlue,line width=.9pt,solid,mark=*,mark size=1.1pt,mark repeat=4]
table[x=step,y=mean,col sep=comma]{Figures/data/aligned_final_token_agreement_mbpp_09.csv};
\addplot[TpBlue,line width=.9pt,dashed,mark=square*,mark size=1.1pt,mark repeat=4]
table[x=step,y=mean,col sep=comma]{Figures/data/aligned_final_token_agreement_mbpp_10.csv};
\addplot[TaskGreen,line width=.9pt,solid,mark=*,mark size=1.1pt,mark repeat=4]
table[x=step,y=mean,col sep=comma]{Figures/data/aligned_final_token_agreement_gsm8k_09.csv};
\addplot[TaskGreen,line width=.9pt,dashed,mark=square*,mark size=1.1pt,mark repeat=4]
table[x=step,y=mean,col sep=comma]{Figures/data/aligned_final_token_agreement_gsm8k_10.csv};
\end{axis}
\end{tikzpicture}
\end{minipage}
\par\vspace{1pt}{\scriptsize \textcolor{AccRed}{\rule[.4ex]{1em}{.9pt}} HumanEval\quad \textcolor{TpBlue}{\rule[.4ex]{1em}{.9pt}} MBPP\quad \textcolor{TaskGreen}{\rule[.4ex]{1em}{.9pt}} GSM8K\qquad \tikz[baseline=-.5ex]\draw[line width=.9pt] (0,0)--(.4,0); $\tau=0.9$\quad \tikz[baseline=-.5ex]\draw[line width=.9pt,dashed] (0,0)--(.4,0); $\tau=1.0$}
\caption{\textbf{Commitment and prediction stability at 7B.} Left: cumulative committed fraction by denoising step. Right: agreement with the final token, aligned to commitment at step zero. Colors identify tasks, and solid/dashed lines use $\tau=0.9/1.0$. Each mean weights valid sub-blocks equally. The left panel includes all emitted tokens, and the right includes predictions observed at each relative step before or at commitment. All runs use sub-block size $S=8$ and scheduler steps $K=32$.\vspace{-0.5cm}}
\label{fig:prediction-stability}
\end{figure}
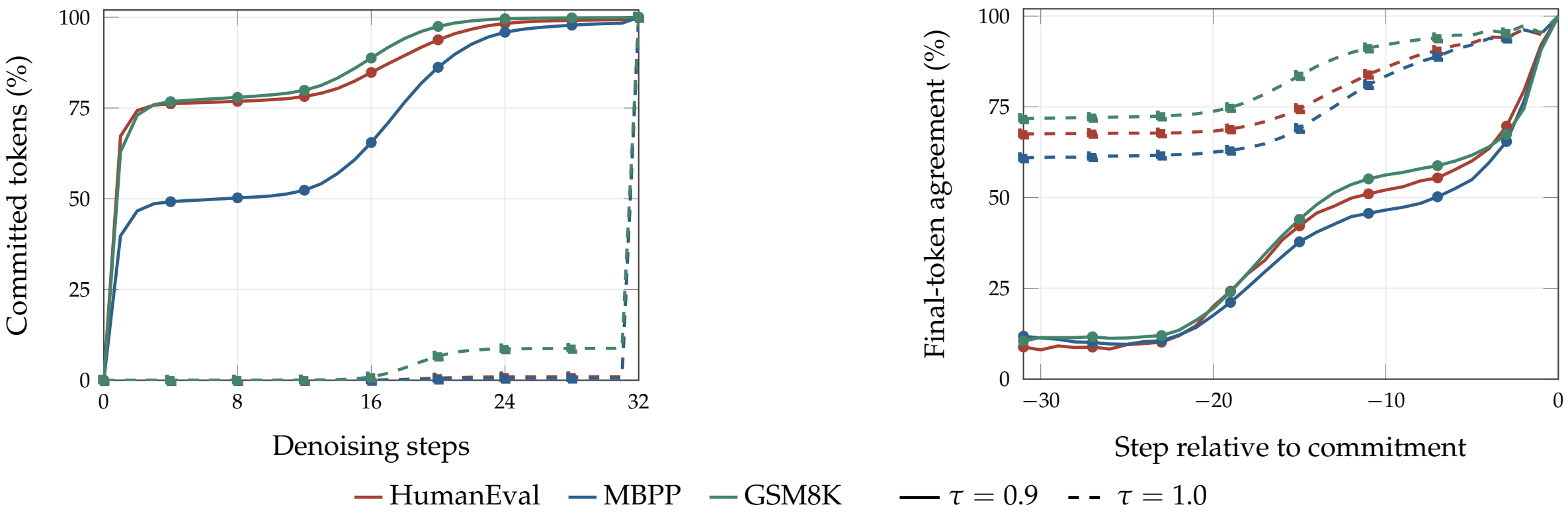

\paragraph{Refining unresolved positions and committing stable predictions.}
At $\tau=0.9$, 17.02--37.47\% of positions change their top-1 token before commitment across the three tasks (Appendix~\ref{app:prediction-stability}). Figure~\ref{fig:prediction-stability} shows how refinement and early commitment share computation: 67.24\% of HumanEval and 39.79\% of MBPP positions commit immediately, while the remaining positions continue updating. The mean number of continuous updates per position is 4.19 on HumanEval and 9.02 on MBPP, compared with 30.89 and 30.93 updates per position at $\tau=1.0$, respectively.

First-step commits are dominated by structural and fixed-format tokens (Table~\ref{tab:early-commit-categories}). Punctuation/operators, whitespace/indentation/newlines, and identifiers/keywords such as \texttt{def} together account for 88.31\%, 86.95\%, and 88.09\% of first-step commits on HumanEval, MBPP, and GSM8K, respectively. Early commitment lets these predictable tokens finish while uncertain tokens needed to construct the solution continue to refine.

\begin{table}[htbp]
\centering\small
\caption{\textbf{Early commitment token categories.} Entries are percentages of first-step commits.}
\label{tab:early-commit-categories}
\begin{tabular}{lrrr}
\hline
Token category & HumanEval & MBPP & GSM8K\\
\hline
Punctuation/operators & 32.73 & 31.87 & 30.01\\
Whitespace/indentation/newlines & 16.49 & 16.49 & 15.06\\
Identifier/keywords & 39.09 & 38.59 & 43.02\\
\textbf{Sum} & \textbf{88.31} & \textbf{86.95} & \textbf{88.09}\\
\hline
\end{tabular}
\end{table}

Among predictions observed one denoising step before commitment at $\tau=0.9$, 90.72--92.07\% already agree with the final token. Stable-suffix statistics quantify the remaining wait after predictions stabilize. On HumanEval, $\tau=1.0$ spends 21.40 denoising steps after stabilization, compared with 1.65 at $\tau=0.9$. On MBPP, the corresponding wait decreases from 19.87 to 3.19 denoising steps (Table~\ref{tab:stable-suffix}). Early commitment lets stable positions finish while allocating further continuous updates to positions whose predictions are still changing or remain below the confidence threshold.

\paragraph{Prediction stability and commitment.}
Table~\ref{tab:prediction-stability-main} summarizes prediction agreement and commitment across all three tasks. At $\tau=0.9$, 98.37--99.90\% of emitted tokens commit by meeting the confidence threshold. Among commits with a preceding prediction, agreement one denoising step before commitment is 90.77--92.50\% for threshold-based commits and 65.32--71.04\% for forced commits (Appendix~\ref{app:prediction-stability}). The final-step fallback therefore handles a small tail with less stable predictions, while confidence-based commitment lets resolved positions finish early.

\begin{table}[htbp]
\centering\small
\caption{\textbf{Prediction stability and commitment at 7B, $S=8$.} Agreement compares the first top-1 prediction with the final token. Immediate and final denote commitment at the first and last scheduled denoising steps. Mean updates counts continuous state transitions. Each value averages equally over valid emitted-token sub-blocks.}
\label{tab:prediction-stability-main}
\begin{tabular}{llrrrr}
\hline
Task & $\tau$ & First/final agree. (\%) & Immediate (\%) & Mean updates & Final step (\%)\\
\hline
\csname @@input\endcsname Tables/prediction_stability.tex
\hline
\end{tabular}
\vspace{-0.5cm}
\end{table}

\subsection{Quality--Throughput Trade-off}
\label{sec:threshold-sensitivity}

Figure~\ref{fig:threshold-performance} sweeps $\tau\in\{0.3,0.5,0.7,0.9,1.0\}$ at 7B on HumanEval Plus, MBPP Plus, and GSM8K using one H200, BF16, $B=32$, and $S=8$. Appendix~\ref{app:threshold-timing} gives the matched timing protocol for SC-dLLM, official Fast-dLLM v2, and Qwen2.5-7B-FT (Figure~\ref{fig:quality-throughput-comparison}).

Relative to $\tau=1.0$, $\tau=0.9$ yields 2.56$\times$, 2.13$\times$, and 2.90$\times$ throughput with score drops of 3.27, 0.79, and 0.85 points on HumanEval Plus, MBPP Plus, and GSM8K, respectively. The earlier commitment in Figure~\ref{fig:prediction-stability} supports this operating point.

Against Qwen2.5-7B-FT, SC-dLLM at $\tau=0.9$ gains 10.78 and 6.79 points on HumanEval Plus and MBPP Plus at 1.85$\times$ and 1.55$\times$ throughput, respectively. On GSM8K, it scores 82.47 versus 82.90 at 2.47$\times$ throughput.

Against official Fast-dLLM v2, $\tau=0.9$ gains 1.83 and 8.47 points on HumanEval Plus and MBPP Plus at 1.27$\times$ and 1.14$\times$ throughput, respectively. On GSM8K, it scores 82.47 versus 83.40 at 1.19$\times$ throughput. At $\tau=1.0$, throughput relative to Fast-dLLM v2 is 0.59$\times$, 0.53$\times$, and 0.53$\times$ in task order.

\vspace{-0.4cm}
\section{Conclusion}
\label{sec:conclusion}

SC-dLLM enables low-data AR-to-semi-continuous conversion by jointly learning endpoint reconstruction and continuous interior denoising, making one predictor compatible with MASK inputs, continuous states, and clean-token context.

SC-dLLM reaches overall scores of 46.8 and 63.89 at 1.5B and 7B, outperforming the AR and discrete-diffusion controls. Ablations support noisy continuous refinement, and trajectories show how early commitment reduces repeated denoising steps after predictions stabilize. At $\tau=0.9$, SC-dLLM improves code quality and throughput over official Fast-dLLM v2.

\linespread{1}\selectfont

\clearpage
{\small
  \setlength{\parfillskip}{0pt plus 1fil}
  \setlength{\bibsep}{5pt plus 1pt minus 1pt}
  \bibliographystyle{iclr2027_conference}
  \bibliography{iclr2027_conference}
}

\clearpage
\raggedbottom
\setlength{\parskip}{0.55\baselineskip}
\setlength{\intextsep}{10pt plus 2pt minus 2pt}
\setlength{\textfloatsep}{16pt plus 2pt minus 3pt}
\appendix
\section{Experimental Details}
\label{app:experimental-details}

\subsection{Model, Data, and Optimization}
\label{app:training-details}

Tables~\ref{tab:training-settings-1p5b} and~\ref{tab:training-settings} list the 1.5B and 7B conversion configurations, respectively.
The tokenizer is inherited from the AR model, with a dedicated mask token registered for corrupted inputs.
The time-conditioning module is initialized with a zero output projection, while the AR weights initialize the backbone, token embeddings, and vocabulary prediction head.
All these parameters remain trainable.
Training examples use same-position reconstruction targets with prompt and padding labels excluded.

\begin{table}[ht]
    \centering
    \small
    \renewcommand{\arraystretch}{1.12}
    \caption{\textbf{1.5B conversion configuration.}}
    \label{tab:training-settings-1p5b}
    \begin{tabularx}{\linewidth}{@{}lX@{}}
        \hline
        Setting & Value \\
        \hline
        AR initialization & Qwen2.5-1.5B-Instruct \\
        Optimizer & AdamW \\
        Training block size & 32 \\
        Global batch size & 256 \\
        Training updates & 6,000 \\
        Learning rate & $2\times10^{-5}$ \\
        Bridge noise scale & $\sigma=0.2$ \\
        Training device allocation & 4 NVIDIA H200 GPUs \\
        \hline
    \end{tabularx}
\end{table}

\begin{table}[ht]
    \centering
    \small
    \renewcommand{\arraystretch}{1.12}
    \caption{\textbf{7B conversion configuration.}}
    \label{tab:training-settings}
    \begin{tabularx}{\linewidth}{@{}lX@{}}
        \hline
        Setting & Value \\
        \hline
        AR initialization & Qwen2.5-7B-Instruct \\
        Training block size & 32 \\
        Global batch size & 256 \\
        Training updates & 3,000 \\
        Learning rate & $1\times10^{-5}$ \\
        Bridge noise scale & $\sigma=0.2$ \\
        Training device allocation & 4 NVIDIA H200 GPUs \\
        \hline
    \end{tabularx}
\end{table}

The Qwen2.5-FT controls retain the AR next-token objective. Fast-dLLM v2-FT starts from the same Qwen initialization and uses our conversion data with the same 1.1B-token budget for discrete block-diffusion training.
Table~\ref{tab:conversion-data} gives the conversion data mixture.
The conversion uses approximately 1.5B packed tokens, including approximately 1.1B non-padding tokens. We report the non-padding count as the conversion budget.

\begin{table}[ht]
    \centering
    \small
    \caption{\textbf{Conversion data mixture.} Token shares are normalized to sum to 100\%.}
    \label{tab:conversion-data}
    \begin{tabularx}{\linewidth}{@{}Xr@{}}
        \hline
        Source & Token share (\%) \\
        \hline
        Nemotron SFT (mathematics, code)~\citep{bercovich2025llama} & 46.51 \\
        MegaScience~\citep{fan2025megascience} & 17.54 \\
        OpenMathInstruct-2~\citep{toshniwal2025openmathinstruct} & 13.22 \\
        OpenCodeInstruct~\citep{ahmad2025opencodeinstruct} & 12.29 \\
        KodCode-V1-SFT-4o~\citep{xu2025kodcode} & 5.43 \\
        Tulu-3 Personas Instruction Following~\citep{lambert2024tulu} & 3.38 \\
        SmolTalk Constraints~\citep{allal2025smollm2} & 1.63 \\
        \hline
        Total & 100.00 \\
        \hline
    \end{tabularx}
\end{table}

\subsection{Implementation Details}
\label{app:implementation-details}

\paragraph{Bridge representation and time conditioning.}
Bridge operations use the pretrained embedding coordinates without normalization, and gradients propagate to the token and mask embeddings.
The time-conditioning map is $f_\phi(\gamma)=\mathrm{MLP}_\phi(\mathrm{PE}(\gamma))$. Its final layer is initialized to zero.
The endpoint branch bypasses this map, so the divergent values of $\gamma(t)$ at $t\in\{0,1\}$ are never computed.

\paragraph{Parallel block reconstruction.}
During interior training, each block attends bidirectionally within the block and causally to noisy preceding blocks. Its eligible response positions share a time, while different blocks have separate times. Only eligible response targets contribute to the reconstruction loss.

\paragraph{Endpoint and interior corruption.}
Continuous endpoint updates use mask and clean-token endpoints with $t_i=0$ and $t_i=1$, respectively. Complementary views exchange the masked and visible response positions so that each response target is supervised once across the two views, as in Equation~\ref{eq:sc-end-loss}. 
For an interior update, all eligible response positions are corrupted and supervised, and we sample time through
\begin{equation}
    \gamma_b\sim\mathcal{P}_{\gamma},\qquad
    t_i=t_b=g(\gamma_b)=\operatorname{sigmoid}(\log\sigma^2-\gamma_b),
    \quad i\in\mathcal{B}_b\cap\mathcal{S}.
    \label{eq:sc-time-sampling}
\end{equation}
Gaussian perturbations are sampled independently across positions even when time is shared. Each optimizer update samples one branch and applies the reconstruction loss.

\subsection{Curriculum and Training Schedule}
\label{app:continuation-details}

Training begins with 1,000 continuous endpoint updates and then uses a 1:1 endpoint:interior mixture. In Equation~\ref{eq:sc-curriculum}, initialization has $\lambda_s=0$, and the subsequent mixture has $\lambda_s=1/2$. Algorithm~\ref{alg:sc-training} gives the update procedure. Appendix~\ref{sec:curriculum-experiments} compares this mixture with ratios of 1:3 and 3:1 and with training without initialization.

\subsection{Sampling Implementation}
\label{app:sampling-details}

\paragraph{Finite bridge updates.}
Equation~\ref{eq:sc-bridge} specifies the marginal distribution at a sampled time.
For a fixed clean endpoint, we use a Brownian-bridge coupling with conditional covariance
$\operatorname{Cov}(z_i(u),z_i(v)\mid x_i)=\sigma^2(\min\{u,v\}-uv)I_d$ for $u,v\in[0,1]$.
For an unresolved position, $0\le t_i<1$.
We advance its time to $t_i'\in[t_i,1]$ and update its state by
\begin{equation}
    z_i'=(1-\alpha_i)z_i+\alpha_i\hat{e}_i
    +\sigma\sqrt{\frac{(t_i'-t_i)(1-t_i')}{1-t_i}}\,\xi_i,
    \qquad
    \alpha_i=\frac{t_i'-t_i}{1-t_i},\quad
    \xi_i\sim\mathcal{N}(0,I_d).
    \label{eq:sc-transition}
\end{equation}
With $\hat{e}_i=e(x_i)$ fixed, this is the exact conditional Gaussian transition of the bridge.
At generation time, the clean endpoint is unknown and $\hat{e}_i$ is its mean embedding under the predicted token distribution.
Holding this mean endpoint fixed within an update gives the Gaussian transition used to simulate Equation~\ref{eq:sc-dynamics}.

\paragraph{Prediction and early-commitment ordering.}
Sub-blocks are processed from left to right, with each forward pass running the full current block against the cached prefix.
The vocabulary distribution is computed once and reused for commitment and the continuous update. Its softmax includes the mask entry, which is suppressed only for discrete token selection.
Before the final step, positions in the active sub-block that pass the confidence threshold are committed first. The remaining positions receive a bridge update from the same pre-commit prediction before the next denoising step, even when no position reaches the threshold.
At the final step, all remaining positions are forcibly committed using the non-mask argmax of that step's prediction, setting $z_i=e(\hat{x}_i)$ and $t_i=1$. This terminal discretization replaces the continuous update and requires no additional forward pass.
Committed positions remain as clean context in subsequent full-block forward passes. Once the sub-block is fully committed, its remaining denoising steps are skipped.

\paragraph{Time schedule.}
We use blocks of 32 tokens and sub-blocks of 8.
Each sub-block has $K=32$ scheduled denoising steps, with denoising steps indexed by $k=0,\ldots,K-1$. All unresolved positions in the active sub-block share the clock
\begin{equation}
    T(k)=
    \begin{cases}
        0, & k=0,\\
        g\!\left(6-16(k/(K-1))^{\rho}\right), & 1\le k<K,\\
        1, & k=K,
    \end{cases}
    \qquad \rho=1.0,
    \label{eq:sc-clock}
\end{equation}
with $g$ defined in Equation~\ref{eq:sc-time-sampling}. As in interior training, time is shared across positions being refined together, while Gaussian perturbations remain independent.
Denoising step $k$ reads unresolved positions at $T(k)$. For $k<K-1$, those still unresolved after the confidence test advance together to $T(k+1)$ through Equation~\ref{eq:sc-transition}.
The last denoising step, $k=K-1$, forcibly commits any remaining positions at the terminal time $T(K)=1$. Thus, $K$ counts denoising steps, while the clock includes the initial state and the final endpoint.
The counter restarts at zero for each sub-block. Future sub-blocks remain masked until activated.
Each sub-block uses at most 32 denoising steps, giving at most 128 across the four sub-blocks of a full 32-token block. This count excludes prompt prefill and block-boundary cache recomputation.

\paragraph{Cache updates and termination.}
Before the next physical block, we recompute the completed block from its committed tokens and append its keys and values to the prefix cache. Intermediate continuous states are never written to this cache, and the terminal block needs no cache update.
Generation stops when an end-of-sequence token has all preceding positions resolved, or the output-length budget is exhausted.

\subsection{Generation Settings}
\label{app:evaluation-panels}

Generation applies the model's chat template with a generation prompt. Math prompts request step-by-step reasoning and a final answer in \verb|\boxed{...}|.
We batch compatible requests with a benchmark-specific batch size. Code generation uses up to 768 new tokens, and other generation tasks use up to 2,048, within a total context limit of 2,048 tokens. Likelihood scoring uses a sequence limit of 4,096. GSM8K, MATH, and IFEval use zero-shot prompts, and MMLU uses five-shot prompts.

\subsection{Scoring and Aggregation}
\label{app:scoring-details}

Code evaluation uses EvalPlus. Base and Plus scores apply the original and extended tests to the same generated program, and code scores report pass@1.

\paragraph{Evaluation seeds.}
We evaluate SC-dLLM at both scales with seeds 2718, 2719, and 2720. For each task column in Table~\ref{tab:main-results}, let $x_{s,j}$ be the score in column $j$ for seed $s$ and $\bar{x}_j$ its mean across seeds. The subscript gives the population standard deviation $\sqrt{\frac{1}{3}\sum_s(x_{s,j}-\bar{x}_j)^2}$. Avg. is the unweighted mean of the nine task scores. HumanEval and MBPP each contribute two columns.

\paragraph{MMLU and GPQA likelihood scoring.}
We follow Fast-dLLM v2's candidate-answer construction and likelihood-based multiple-choice protocol~\citep{wu2026fast}.
The question and option texts are visible as context, while the answer label being scored is masked and never supplied as a visible target.
For an answer target at position $j$, SC-dLLM uses the model's raw vocabulary logits at position $j$, consistent with same-position reconstruction. AR scoring uses its next-token alignment.
This evaluation reads the masked-endpoint prediction directly, giving scores that are independent of the early-commitment threshold.
Writing $s_\theta(a;c)$ for the conditional log-likelihood score of candidate label $a$ under context $c$, we predict $\hat a=\arg\max_{a\in\mathcal A}s_\theta(a;c)$ over the shared answer set $\mathcal A$ and report accuracy against the gold label.

\subsection{Three-Task Threshold Sweep and Timing}
\label{app:threshold-timing}

\begin{figure}[htbp]
\centering
\begin{tikzpicture}
\begin{groupplot}[
  group style={group size=3 by 1, horizontal sep=0.85cm},
  scale only axis, width=3.65cm, height=3.50cm,
  axis lines=left, axis line style={black!75},
  ymajorgrids, grid style={gray!14},
  xlabel={Throughput (tokens/s)},
  label style={font=\scriptsize}, tick label style={font=\scriptsize},
  title style={font=\small}, scaled x ticks=false,
  xticklabel style={/pgf/number format/1000 sep={}},
  legend style={font=\scriptsize, draw=gray!30, fill=white,
    inner sep=3pt, cells={anchor=west}},
  clip=false]
\nextgroupplot[title={HumanEval Plus}, ylabel={Score (\%)},
  xmin=200,xmax=1800,ymin=5,ymax=72,xtick={400,1000,1600},
  legend to name=thresholdlegend,legend columns=3]
\addplot[color=AccRed,line width=0.9pt,mark=*,mark size=1.35pt]
  table[x=sc_tps,y=sc_score,col sep=comma]{Figures/data/speed_humaneval.csv};
\addlegendentry{SC-dLLM}
\addplot[color=TpBlue,line width=0.9pt,mark=square*,mark size=1.35pt]
  table[x=fast_tps,y=fast_score,col sep=comma]{Figures/data/speed_humaneval.csv};
\addlegendentry{Fast-dLLM v2}
\addplot[only marks,color=TaskGreen,mark=triangle*,mark size=2.5pt,
  nodes near coords={Qwen},
  every node near coord/.append style={font=\tiny,text=TaskGreen,anchor=north,yshift=-3pt}]
  table[x=humaneval_tps,y=humaneval_plus,col sep=comma]{Figures/data/speed_qwen_ft.csv};
\addlegendentry{Qwen2.5-7B-FT}
\node[font=\tiny,text=AccRed,anchor=south west] at (axis cs:933,61) {$\tau=.9$};
\node[font=\tiny,text=AccRed,anchor=south] at (axis cs:364,64.24) {$1.0$};
\node[font=\tiny,text=TpBlue,anchor=north east] at (axis cs:733,59.15) {$\tau=.9$};
\node[font=\tiny,text=TpBlue,anchor=south west] at (axis cs:612,62.20) {$1.0$};
\nextgroupplot[title={MBPP Plus},xmin=200,xmax=1900,ymin=5,ymax=72,
  xtick={400,1000,1600}]
\addplot[color=AccRed,line width=0.9pt,mark=*,mark size=1.35pt]
  table[x=sc_tps,y=sc_score,col sep=comma]{Figures/data/speed_mbpp.csv};
\addplot[color=TpBlue,line width=0.9pt,mark=square*,mark size=1.35pt]
  table[x=fast_tps,y=fast_score,col sep=comma]{Figures/data/speed_mbpp.csv};
\addplot[only marks,color=TaskGreen,mark=triangle*,mark size=2.5pt,
  nodes near coords={Qwen},
  every node near coord/.append style={font=\tiny,text=TaskGreen,anchor=south east,xshift=-2pt,yshift=1pt}]
  table[x=mbpp_tps,y=mbpp_plus,col sep=comma]{Figures/data/speed_qwen_ft.csv};
\node[font=\tiny,text=AccRed,anchor=south west] at (axis cs:846,58.99) {$\tau=.9$};
\node[font=\tiny,text=AccRed,anchor=south] at (axis cs:398,59.79) {$1.0$};
\node[font=\tiny,text=TpBlue,anchor=north east] at (axis cs:741,50.53) {$\tau=.9$};
\node[font=\tiny,text=TpBlue,anchor=south] at (axis cs:755,51.85) {$1.0$};
\nextgroupplot[title={GSM8K},xmin=200,xmax=2200,ymin=48,ymax=91,
  xtick={400,1200,2000},ytick={50,60,70,80,90}]
\addplot[color=AccRed,line width=0.9pt,mark=*,mark size=1.35pt]
  table[x=sc_tps,y=sc_score,col sep=comma]{Figures/data/speed_gsm8k.csv};
\addplot[color=TpBlue,line width=0.9pt,mark=square*,mark size=1.35pt]
  table[x=fast_tps,y=fast_score,col sep=comma]{Figures/data/speed_gsm8k.csv};
\addplot[only marks,color=TaskGreen,mark=triangle*,mark size=2.5pt,
  nodes near coords={Qwen},
  every node near coord/.append style={font=\tiny,text=TaskGreen,anchor=north west,xshift=2pt,yshift=-8pt}]
  table[x=gsm8k_tps,y=gsm8k_score,col sep=comma]{Figures/data/speed_qwen_ft.csv};
\node[font=\tiny,text=AccRed,anchor=north east] at (axis cs:1171,82.47) {$\tau=.9$};
\node[font=\tiny,text=AccRed,anchor=south] at (axis cs:403,83.32) {$1.0$};
\node[font=\tiny,text=TpBlue,anchor=south west] at (axis cs:985,83.40) {$\tau=.9$};
\node[font=\tiny,text=TpBlue,anchor=south] at (axis cs:766,83.93) {$1.0$};
\end{groupplot}
\end{tikzpicture}
\par\smallskip\pgfplotslegendfromname{thresholdlegend}
\caption{\textbf{Complete quality--throughput comparison at 7B.} Red circles show SC-dLLM and blue squares show official Fast-dLLM v2, with all five tested thresholds connected in threshold order. Labels identify $\tau=0.9$ and $1.0$. Green triangles show Qwen2.5-7B-FT, pairing its measured throughput with its task score from Table~\ref{tab:main-results}.}
\label{fig:quality-throughput-comparison}
\end{figure}
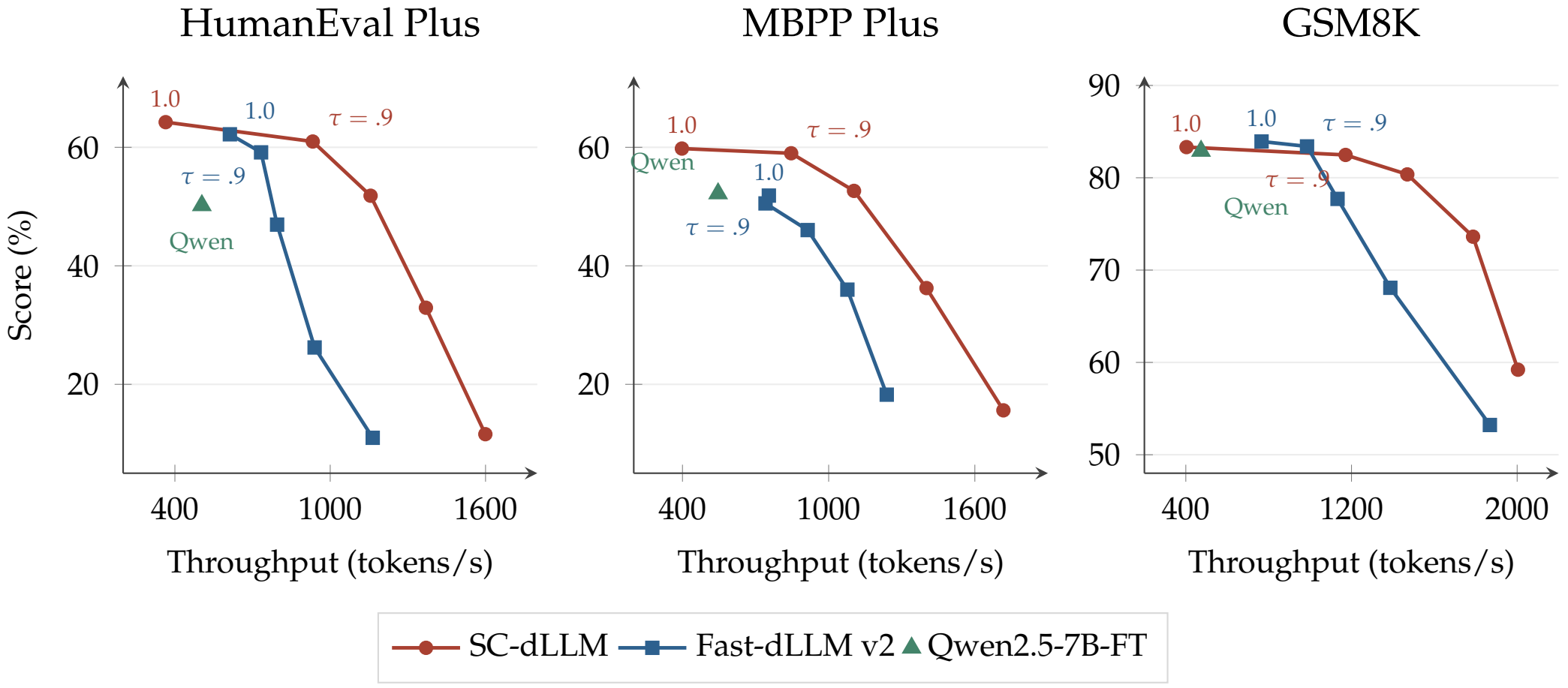

Figures~\ref{fig:threshold-performance} and~\ref{fig:quality-throughput-comparison} evaluate the threshold sweep at 7B on HumanEval Plus, MBPP Plus, and GSM8K for $\tau\in\{0.3,0.5,0.7,0.9,1.0\}$. SC-dLLM and official Fast-dLLM v2 run on one H200 with BF16 parameters and forward computation, seed 2718, block size 32, sub-block size 8, and context limit 2,048. Code scores are pass@1 under the extended EvalPlus tests. GSM8K uses flexible-extract exact match.

Qwen2.5-7B-FT uses the same H200, numerical precision, and timing protocol, reaching 504.19, 546.16, and 473.62 tokens/s on HumanEval, MBPP, and GSM8K, respectively. Figure~\ref{fig:quality-throughput-comparison} plots these throughputs against its corresponding scores of 50.2, 52.2, and 82.9 from Table~\ref{tab:main-results}.

Throughput is measured in generated tokens per second.

\paragraph{Why $\tau=1.0$ is slower than AR decoding.}
At $\tau=1.0$, confidence-based commitment rarely activates before the final scheduled denoising step: over 99\% of positions on HumanEval and MBPP commit at the last step (Table~\ref{tab:prediction-stability}). An eight-token sub-block therefore typically uses nearly all 32 denoising steps, with each forward pass processing the full current block against the cached prefix. AR decoding emits one new token per forward pass. The repeated block forward passes and continuous-state updates add computation per emitted token, making full refinement expensive despite parallel prediction within each block. SC-dLLM's measured throughput at $\tau=1.0$ is 0.72$\times$, 0.73$\times$, and 0.85$\times$ that of Qwen2.5-7B-FT on HumanEval, MBPP, and GSM8K, respectively.

\paragraph{Benefits of early commitment at $\tau=0.9$.}
The lower threshold lets confident positions finish early while unresolved predictions continue to refine. Once a sub-block is complete, the sampler skips its remaining denoising steps. On HumanEval and MBPP, the mean wait after the predicted token stabilizes falls from 21.40 to 1.65 denoising steps and from 19.87 to 3.19, respectively (Table~\ref{tab:stable-suffix}). Early commitment thus removes much of the computation spent waiting after predictions have stopped changing. Measured throughput rises by 2.56$\times$, 2.13$\times$, and 2.90$\times$ over $\tau=1.0$ on HumanEval, MBPP, and GSM8K, with score decreases of 3.27, 0.79, and 0.85 points. At this operating point, SC-dLLM outperforms Qwen2.5-7B-FT on both code tasks while achieving 1.85$\times$ and 1.55$\times$ throughput; on GSM8K, it reaches 2.47$\times$ throughput with scores of 82.47 versus 82.90. These results motivate $\tau=0.9$ for efficient generation with continuous refinement.

\paragraph{Evaluation scope.}
With a suitable action interface, an embodied extension of SC-dLLM could be evaluated on the simulated physical tasks in WorldLeague~\citep{zhou2026worldleague}.
A multimodal extension would require separate security evaluation, including the backdoor risks studied by DiSP~\citep{wan2026self}.

\section{Ablation Studies and Trajectory Analysis}
\label{app:ablations}

For the training-design ablations and fixed-weight inference interventions (Tables~\ref{tab:curriculum-results} and~\ref{tab:inference-interventions}), we repeat evaluation with seeds 2718, 2719, and 2720, using the same trained checkpoint across the three evaluations for each configuration.

\subsection{Fixed-Weight Inference Interventions}
\label{app:inference-interventions}

We hold the trained SC-dLLM weights fixed and vary the inference procedure at 1.5B and 7B. The continuous sampler carries unresolved states between denoising steps through Equation~\ref{eq:sc-transition}. The discrete sampler uses Fast-dLLM v2's decoding procedure on the same weights. At $\tau=0.9$, the state-reset intervention returns unresolved positions to MASK at each iteration and is represented by the discrete/reset row. The no-noise intervention removes the Gaussian term from the continuous update while retaining state feedback.

The continuous sampler improves the average by 2.09/2.12 points at 1.5B and 1.31/0.84 points at 7B for $\tau=0.9/1.0$ (Table~\ref{tab:inference-interventions}). Removing inference noise reduces the average by 1.56 and 1.23 points. MMLU and GPQA use endpoint-likelihood scoring (Appendix~\ref{app:scoring-details}).

\begin{table}[htbp]
\centering\footnotesize
\setlength{\tabcolsep}{2pt}
\caption{\textbf{Inference interventions with fixed SC-dLLM weights.} HE and MB denote HumanEval and MBPP, and B/P denote Base/Plus. All scores are percentages. Avg. equally weights the nine scores.}
\label{tab:inference-interventions}
\begin{tabular*}{\linewidth}{@{\extracolsep{\fill}}lll*{10}{r}@{}}
\hline
Size & $\tau$ & Sampler & HE B & HE P & MB B & MB P & GSM8K & MATH & IFEval & MMLU & GPQA & Avg.\\
\hline
\csname @@input\endcsname Tables/inference_interventions.tex
\hline
\end{tabular*}
\end{table}

\subsection{Training Noise, Mixture, and Initialization}
\label{sec:curriculum-experiments}

Table~\ref{tab:curriculum-results} varies the training noise scale, the ratio of endpoint to interior updates, and continuous endpoint initialization for the 1.5B model. Generation uses $\tau=1.0$. The default endpoint:interior ratio is 1:1, and the default noise scale is $\sigma=0.2$.

The noise sweep peaks at $\sigma=0.2$ and declines with stronger perturbations. Increasing the interior-update fraction from 1/4 to 3/4 raises the average from 44.59 to 46.42. Continuous endpoint initialization improves the 1:1 mixture from 43.19 to 46.21. The mixture and initialization results support preparing endpoint prediction and then emphasizing interior denoising.

\begin{table}[htbp]
\centering\footnotesize
\setlength{\tabcolsep}{2pt}
\caption{\textbf{Training-design ablations at 1.5B.} Scores are percentages at $\tau=1.0$. Avg. equally weights the nine task columns. The $\sigma=0.2$ and initialized 1:1 rows specify the default configuration for the two sweeps.}
\label{tab:curriculum-results}
\begin{tabular*}{\linewidth}{@{\extracolsep{\fill}}l*{10}{r}@{}}
\hline
Configuration & HE B & HE P & MB B & MB P & GSM8K & MATH & IFEval & MMLU & GPQA & Avg.\\
\hline
\csname @@input\endcsname Tables/training_ablations.tex
\hline
\end{tabular*}
\end{table}

\paragraph{Direct combination with MLFM.}
We continue the official 1.5B Fast-dLLM v2 model with MLFM on our 1.1B-token conversion data. This direct combination scores 7.03--8.71 across the four code metrics (Table~\ref{tab:direct-combination}), below SC-dLLM's 41.5--48.7 in Table~\ref{tab:main-results}. The comparison favors the complete SC-dLLM adaptation over directly combining these components. 

\begin{table}[htbp]
\centering\small
\caption{\textbf{Direct Fast-dLLM v2 + MLFM combination.} Code pass@1 (\%).}
\label{tab:direct-combination}
\begin{tabular}{lrrrr}
\hline
Model & HE Base & HE Plus & MBPP Base & MBPP Plus\\
\hline
\csname @@input\endcsname Tables/direct_combination.tex
\hline
\end{tabular}
\end{table}

\subsection{Denoising Steps, Sub-block Size, and Clock}
\label{app:sampler-sensitivity}

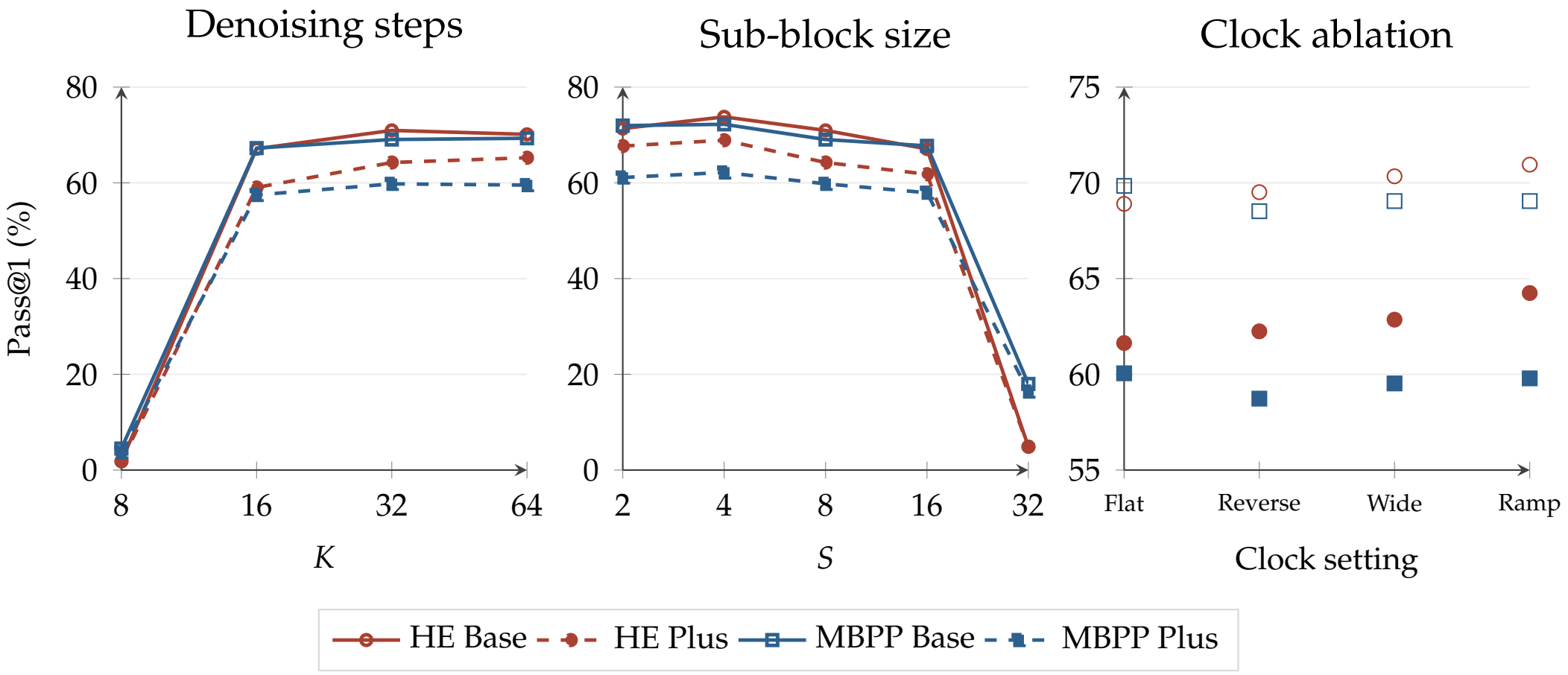
\begin{figure}[htbp]
\centering
\begin{tikzpicture}
\begin{groupplot}[
  group style={group size=3 by 1,horizontal sep=0.85cm},
  scale only axis,width=3.60cm,height=3.4cm,
  axis lines=left,axis line style={black!75},
  ymajorgrids,grid style={gray!14},
  label style={font=\scriptsize},tick label style={font=\scriptsize},
  title style={font=\small},
  legend style={font=\scriptsize,draw=gray!30,cells={anchor=west}}]
\nextgroupplot[title={Denoising steps},xlabel={$K$},ylabel={Pass@1 (\%)},
  xmode=log,log basis x=2,xtick={8,16,32,64},xticklabels={8,16,32,64},
  ymin=0,ymax=80,legend to name=sensitivitylegend,legend columns=4]
\addplot[AccRed,line width=.9pt,mark=o,mark size=1.35pt] table[x=x,y=he_base,col sep=comma]{Figures/data/sensitivity_steps.csv};
\addlegendentry{HE Base}
\addplot[AccRed,line width=.9pt,mark=*,mark size=1.35pt,dashed] table[x=x,y=he_plus,col sep=comma]{Figures/data/sensitivity_steps.csv};
\addlegendentry{HE Plus}
\addplot[TpBlue,line width=.9pt,mark=square,mark size=1.35pt] table[x=x,y=mbpp_base,col sep=comma]{Figures/data/sensitivity_steps.csv};
\addlegendentry{MBPP Base}
\addplot[TpBlue,line width=.9pt,mark=square*,mark size=1.35pt,dashed] table[x=x,y=mbpp_plus,col sep=comma]{Figures/data/sensitivity_steps.csv};
\addlegendentry{MBPP Plus}
\nextgroupplot[title={Sub-block size},xlabel={$S$},xmode=log,log basis x=2,
  xtick={2,4,8,16,32},xticklabels={2,4,8,16,32},ymin=0,ymax=80]
\addplot[AccRed,line width=.9pt,mark=o,mark size=1.35pt] table[x=x,y=he_base,col sep=comma]{Figures/data/sensitivity_subblock.csv};
\addplot[AccRed,line width=.9pt,mark=*,mark size=1.35pt,dashed] table[x=x,y=he_plus,col sep=comma]{Figures/data/sensitivity_subblock.csv};
\addplot[TpBlue,line width=.9pt,mark=square,mark size=1.35pt] table[x=x,y=mbpp_base,col sep=comma]{Figures/data/sensitivity_subblock.csv};
\addplot[TpBlue,line width=.9pt,mark=square*,mark size=1.35pt,dashed] table[x=x,y=mbpp_plus,col sep=comma]{Figures/data/sensitivity_subblock.csv};
\nextgroupplot[title={Clock ablation},xlabel={Clock setting},
  xtick={0,1,2,3},xticklabels={Flat,Reverse,Wide,Ramp},
  xticklabel style={font=\tiny},ymin=55,ymax=75]
\addplot[AccRed,only marks,mark=o,mark size=1.8pt] table[x=x,y=he_base,col sep=comma]{Figures/data/sensitivity_clock.csv};
\addplot[AccRed,only marks,mark=*,mark size=1.8pt] table[x=x,y=he_plus,col sep=comma]{Figures/data/sensitivity_clock.csv};
\addplot[TpBlue,only marks,mark=square,mark size=1.8pt] table[x=x,y=mbpp_base,col sep=comma]{Figures/data/sensitivity_clock.csv};
\addplot[TpBlue,only marks,mark=square*,mark size=1.8pt] table[x=x,y=mbpp_plus,col sep=comma]{Figures/data/sensitivity_clock.csv};
\end{groupplot}
\end{tikzpicture}
\par\smallskip\pgfplotslegendfromname{sensitivitylegend}
\caption{\textbf{Sampling sensitivity at 7B.} All settings use $\tau=1.0$ and blocks of 32 tokens. The first two panels connect measured values of $K$ and $S$. Clock settings in the third panel are categorical.}
\label{fig:sampler-sensitivity}
\end{figure}

Figure~\ref{fig:sampler-sensitivity} varies sampling settings for the 7B model at $\tau=1.0$. The default method uses $K=32$ denoising steps per sub-block, sub-block size $S=8$, and the block-shared clock with $\rho=1.0$ in Equation~\ref{eq:sc-clock}.

The clock sweep fixes $\tau=1.0$, $K=32$, block size 32, sub-block size 8, and evaluation seed 2720, varying only the clock exponents. Flat uses the shared $\rho=1.0$; the other settings replace it with position-dependent $\rho_j$, assigned from left to right over the initially unknown positions in each block. The ramp, reverse, and wide settings use linearly spaced exponents from 0.8 to 1.2, from 1.2 to 0.8, and from 0.6 to 1.4, respectively, including both endpoints. When a block has only one initially unknown position, all four settings use $\rho=1.0$.

The step sweep tests how much continuous refinement the trained model needs. At $K=8$, HumanEval Plus and MBPP Plus score 1.83 and 3.70. Increasing $K$ to 16 raises them to 59.02 and 57.47, and $K=32$ reaches 64.24 and 59.79. Increasing $K$ to 64 changes these scores to 65.24 and 59.52. Sub-block size $S=4$ gives the highest code scores in the size sweep, including 68.90 on HumanEval Plus and 62.17 on MBPP Plus. At $S=32$, these scores fall to 4.88 and 16.40. The clock variants span 61.63--64.24 on HumanEval Plus and 58.73--60.05 on MBPP Plus. The large gain from $K=8$ to $K=32$ and small changes from $K=32$ to $K=64$ motivate providing enough refinement capacity and using confidence to stop individual positions early.

\subsection{Prediction Stability and Commitment}
\label{app:prediction-stability}

We record trajectories for 164 HumanEval, 378 MBPP, and 1,319 GSM8K prompts at each of $\tau\in\{0.9,1.0\}$, using the 7B model, $S=8$, $K=32$, $\sigma=0.2$, and seed 2718. The physical cache block contains 32 tokens. Generation limits are 768 new tokens for the code tasks and 2,048 for GSM8K. Parameters and forward computation use BF16; bridge probabilities, posterior means, and recorded measurements use FP32. Statistics include all valid emitted-token sub-blocks. Table~\ref{tab:prediction-stability} summarizes commitment and prediction agreement.

The first prediction has index 1. Let $u_j(k)$ be the fraction of emitted tokens in sub-block $j$ that are unresolved before denoising step $k$. The cumulative committed fraction after $k<32$ denoising steps is $1-\mathbb E_j[u_j(k+1)]$, and the mean number of continuous updates is $\sum_{k=2}^{32}\mathbb E_j[u_j(k)]$. At denoising step 32 all remaining positions are committed. These statistics assign equal weight to each valid sub-block, including tail sub-blocks.

\begin{figure}[htbp]
\centering
\begin{minipage}{.32\linewidth}\centering
\begin{tikzpicture}
\begin{axis}[scale only axis,width=3.10cm,height=2.6cm,axis line style={black!75},grid=major,grid style={gray!14},label style={font=\scriptsize},tick label style={font=\tiny},title style={font=\small},xmin=-31,xmax=0,xtick={-30,-20,-10,0},ymin=0,ymax=102,ylabel={Agreement (\%)},title={HumanEval},]
\addplot[AccRed,line width=.9pt,solid,mark=*,mark size=1.1pt,mark repeat=4]
table[x=step,y=mean,col sep=comma]{Figures/data/aligned_final_token_agreement_humaneval_09.csv};
\addplot[AccRed,line width=.9pt,dashed,mark=square*,mark size=1.1pt,mark repeat=4]
table[x=step,y=mean,col sep=comma]{Figures/data/aligned_final_token_agreement_humaneval_10.csv};
\end{axis}
\end{tikzpicture}
\end{minipage}
\hfill
\begin{minipage}{.32\linewidth}\centering
\begin{tikzpicture}
\begin{axis}[scale only axis,width=3.10cm,height=2.6cm,axis line style={black!75},grid=major,grid style={gray!14},label style={font=\scriptsize},tick label style={font=\tiny},title style={font=\small},xmin=-31,xmax=0,xtick={-30,-20,-10,0},ymin=0,ymax=102,ylabel={Agreement (\%)},title={MBPP},]
\addplot[TpBlue,line width=.9pt,solid,mark=*,mark size=1.1pt,mark repeat=4]
table[x=step,y=mean,col sep=comma]{Figures/data/aligned_final_token_agreement_mbpp_09.csv};
\addplot[TpBlue,line width=.9pt,dashed,mark=square*,mark size=1.1pt,mark repeat=4]
table[x=step,y=mean,col sep=comma]{Figures/data/aligned_final_token_agreement_mbpp_10.csv};
\end{axis}
\end{tikzpicture}
\end{minipage}
\hfill
\begin{minipage}{.32\linewidth}\centering
\begin{tikzpicture}
\begin{axis}[scale only axis,width=3.10cm,height=2.6cm,axis line style={black!75},grid=major,grid style={gray!14},label style={font=\scriptsize},tick label style={font=\tiny},title style={font=\small},xmin=-31,xmax=0,xtick={-30,-20,-10,0},ymin=0,ymax=102,ylabel={Agreement (\%)},title={GSM8K},]
\addplot[TaskGreen,line width=.9pt,solid,mark=*,mark size=1.1pt,mark repeat=4]
table[x=step,y=mean,col sep=comma]{Figures/data/aligned_final_token_agreement_gsm8k_09.csv};
\addplot[TaskGreen,line width=.9pt,dashed,mark=square*,mark size=1.1pt,mark repeat=4]
table[x=step,y=mean,col sep=comma]{Figures/data/aligned_final_token_agreement_gsm8k_10.csv};
\end{axis}
\end{tikzpicture}
\end{minipage}
\par\medskip
\begin{minipage}{.32\linewidth}\centering
\begin{tikzpicture}
\begin{axis}[scale only axis,width=3.10cm,height=2.6cm,axis line style={black!75},grid=major,grid style={gray!14},label style={font=\scriptsize},tick label style={font=\tiny},title style={font=\small},xmin=-31,xmax=0,xtick={-30,-20,-10,0},ymin=0,ymax=102,ylabel={Confidence (\%)},]
\addplot[AccRed,line width=.9pt,solid,mark=*,mark size=1.1pt,mark repeat=4]
table[x=step,y=mean,col sep=comma]{Figures/data/aligned_confidence_humaneval_09.csv};
\addplot[AccRed,line width=.9pt,dashed,mark=square*,mark size=1.1pt,mark repeat=4]
table[x=step,y=mean,col sep=comma]{Figures/data/aligned_confidence_humaneval_10.csv};
\end{axis}
\end{tikzpicture}
\end{minipage}
\hfill
\begin{minipage}{.32\linewidth}\centering
\begin{tikzpicture}
\begin{axis}[scale only axis,width=3.10cm,height=2.6cm,axis line style={black!75},grid=major,grid style={gray!14},label style={font=\scriptsize},tick label style={font=\tiny},title style={font=\small},xmin=-31,xmax=0,xtick={-30,-20,-10,0},ymin=0,ymax=102,ylabel={Confidence (\%)},]
\addplot[TpBlue,line width=.9pt,solid,mark=*,mark size=1.1pt,mark repeat=4]
table[x=step,y=mean,col sep=comma]{Figures/data/aligned_confidence_mbpp_09.csv};
\addplot[TpBlue,line width=.9pt,dashed,mark=square*,mark size=1.1pt,mark repeat=4]
table[x=step,y=mean,col sep=comma]{Figures/data/aligned_confidence_mbpp_10.csv};
\end{axis}
\end{tikzpicture}
\end{minipage}
\hfill
\begin{minipage}{.32\linewidth}\centering
\begin{tikzpicture}
\begin{axis}[scale only axis,width=3.10cm,height=2.6cm,axis line style={black!75},grid=major,grid style={gray!14},label style={font=\scriptsize},tick label style={font=\tiny},title style={font=\small},xmin=-31,xmax=0,xtick={-30,-20,-10,0},ymin=0,ymax=102,ylabel={Confidence (\%)},]
\addplot[TaskGreen,line width=.9pt,solid,mark=*,mark size=1.1pt,mark repeat=4]
table[x=step,y=mean,col sep=comma]{Figures/data/aligned_confidence_gsm8k_09.csv};
\addplot[TaskGreen,line width=.9pt,dashed,mark=square*,mark size=1.1pt,mark repeat=4]
table[x=step,y=mean,col sep=comma]{Figures/data/aligned_confidence_gsm8k_10.csv};
\end{axis}
\end{tikzpicture}
\end{minipage}
\par\medskip
\begin{minipage}{.32\linewidth}\centering
\begin{tikzpicture}
\begin{axis}[scale only axis,width=3.10cm,height=2.6cm,axis line style={black!75},grid=major,grid style={gray!14},label style={font=\scriptsize},tick label style={font=\tiny},title style={font=\small},xmin=1,xmax=32,xtick={1,8,16,24,32},ymin=0,ymax=50,ylabel={Token changes (\%)},xlabel={Denoising step},]
\addplot[AccRed,line width=.9pt,solid,mark=*,mark size=1.1pt,mark repeat=4]
table[x=step,y=mean,col sep=comma]{Figures/data/step_top1_flip_humaneval_09.csv};
\addplot[AccRed,line width=.9pt,dashed,mark=square*,mark size=1.1pt,mark repeat=4]
table[x=step,y=mean,col sep=comma]{Figures/data/step_top1_flip_humaneval_10.csv};
\end{axis}
\end{tikzpicture}
\end{minipage}
\hfill
\begin{minipage}{.32\linewidth}\centering
\begin{tikzpicture}
\begin{axis}[scale only axis,width=3.10cm,height=2.6cm,axis line style={black!75},grid=major,grid style={gray!14},label style={font=\scriptsize},tick label style={font=\tiny},title style={font=\small},xmin=1,xmax=32,xtick={1,8,16,24,32},ymin=0,ymax=50,ylabel={Token changes (\%)},xlabel={Denoising step},]
\addplot[TpBlue,line width=.9pt,solid,mark=*,mark size=1.1pt,mark repeat=4]
table[x=step,y=mean,col sep=comma]{Figures/data/step_top1_flip_mbpp_09.csv};
\addplot[TpBlue,line width=.9pt,dashed,mark=square*,mark size=1.1pt,mark repeat=4]
table[x=step,y=mean,col sep=comma]{Figures/data/step_top1_flip_mbpp_10.csv};
\end{axis}
\end{tikzpicture}
\end{minipage}
\hfill
\begin{minipage}{.32\linewidth}\centering
\begin{tikzpicture}
\begin{axis}[scale only axis,width=3.10cm,height=2.6cm,axis line style={black!75},grid=major,grid style={gray!14},label style={font=\scriptsize},tick label style={font=\tiny},title style={font=\small},xmin=1,xmax=32,xtick={1,8,16,24,32},ymin=0,ymax=50,ylabel={Token changes (\%)},xlabel={Denoising step},]
\addplot[TaskGreen,line width=.9pt,solid,mark=*,mark size=1.1pt,mark repeat=4]
table[x=step,y=mean,col sep=comma]{Figures/data/step_top1_flip_gsm8k_09.csv};
\addplot[TaskGreen,line width=.9pt,dashed,mark=square*,mark size=1.1pt,mark repeat=4]
table[x=step,y=mean,col sep=comma]{Figures/data/step_top1_flip_gsm8k_10.csv};
\end{axis}
\end{tikzpicture}
\end{minipage}
\par\smallskip{\scriptsize \textcolor{AccRed}{\rule[.4ex]{1em}{.9pt}} HumanEval\quad \textcolor{TpBlue}{\rule[.4ex]{1em}{.9pt}} MBPP\quad \textcolor{TaskGreen}{\rule[.4ex]{1em}{.9pt}} GSM8K\qquad \tikz[baseline=-.5ex]\draw[line width=.9pt] (0,0)--(.4,0); $\tau=0.9$\quad \tikz[baseline=-.5ex]\draw[line width=.9pt,dashed] (0,0)--(.4,0); $\tau=1.0$}
\caption{\textbf{Prediction dynamics.} Top: agreement with the final token. Middle: confidence in the current top-1 prediction. Both align predictions to commitment at relative step zero. Bottom: token-change rate among unresolved positions at each denoising step. Colors identify tasks; solid/dashed curves use $\tau=0.9/1.0$.}
\label{fig:precommit-curves}
\end{figure}
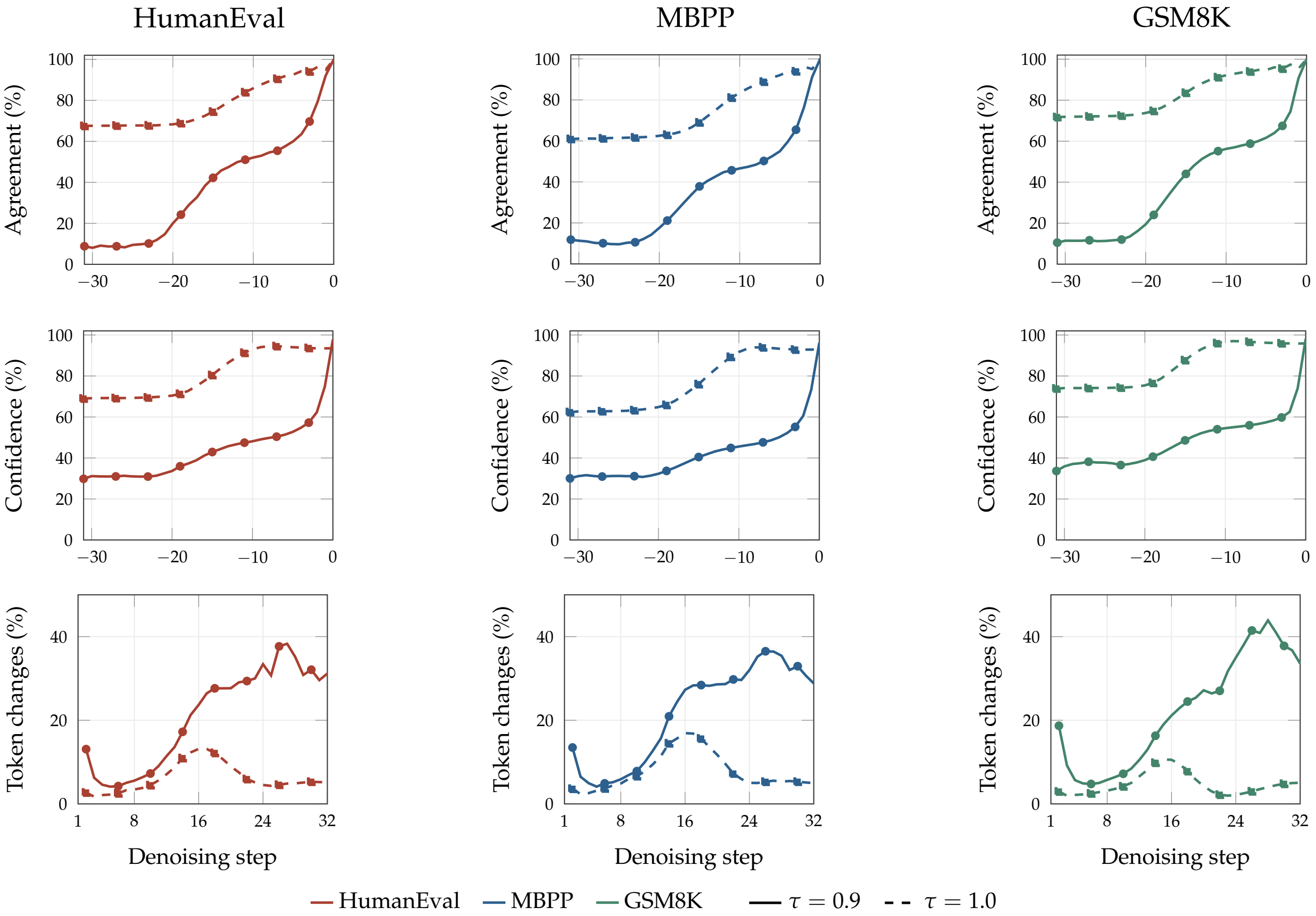

At each relative step in Figure~\ref{fig:precommit-curves}, agreement compares the current non-mask top-1 prediction with the final committed token. Confidence is the probability of the current prediction. The token-change rate is the fraction whose top-1 token differs from its preceding prediction. Each point averages the available observations within each valid sub-block and then equally across those sub-blocks. The first two rows align observations by commitment; the last row uses the denoising step index and includes positions still unresolved before that denoising step.

For each emitted token, the final stable suffix begins at the first prediction after which the top-1 token remains equal to the committed token. Stable waiting is the commitment step minus this starting step. Table~\ref{tab:stable-suffix} reports this waiting time and the fraction of tokens whose predictions change at least once, both averaged within sub-blocks and then equally across valid sub-blocks.
Across samples of the same prompt, token-level prediction disagreement can guide resampling, as in dVoting~\citep{feng2026dvoting}.

\begin{table}[htbp]
\centering\small
\caption{\textbf{Prediction changes and stable waiting at 7B, $S=8$.} Changed denotes at least one top-1 change before commitment. Waiting counts denoising steps after the final stable suffix begins.}
\label{tab:stable-suffix}
\begin{tabular}{llrr}
\hline
Task & $\tau$ & Changed (\%) & Stable waiting (steps)\\
\hline
\csname @@input\endcsname Tables/stable_suffix.tex
\hline
\end{tabular}
\end{table}

\begin{table}[htbp]
\centering\small
\caption{\textbf{Prediction and commitment statistics at 7B, $S=8$.} Agreement compares the first prediction with the final token. Immediate and final denote commitment at the first and last scheduled denoising steps. Updates counts continuous state transitions. All columns average equally over valid emitted-token sub-blocks.}
\label{tab:prediction-stability}
\begin{tabular}{llrrrr}
\hline
Task & $\tau$ & Agreement (\%) & Immediate (\%) & Updates & Final (\%)\\
\hline
\csname @@input\endcsname Tables/prediction_stability.tex
\hline
\end{tabular}
\end{table}

\paragraph{Threshold-based and forced commitment.}
Table~\ref{tab:commit-strata} separates positions that meet the confidence threshold (natural) from those committed by the final-step fallback (forced). At $\tau=0.9$, 98.37--99.90\% of emitted tokens commit naturally. Among natural commits with a preceding prediction, agreement one denoising step before commitment is 90.77--92.50\%, compared with 65.32--71.04\% for forced commits. The fallback therefore handles a small tail with less stable predictions. At $\tau=1.0$, 91.16--99.40\% of tokens reach forced commitment, with 94.81--95.02\% agreement one denoising step beforehand. Requiring unit confidence keeps many predictions that already match their final token in the continuous loop until the denoising step budget is exhausted.

\begin{table}[htbp]
\centering\small
\setlength{\tabcolsep}{5pt}
\caption{\textbf{Commitment strata at 7B, $S=8$.} Natural share is the percentage of emitted tokens meeting the threshold. Agreement at relative step $-1$ is measured separately within each stratum and excludes immediate commits. Confidence is measured at forced commitment. Agreement and confidence average within each contributing sub-block and then equally over sub-blocks. All entries are percentages.}
\label{tab:commit-strata}
\begin{tabular}{llrrrr}
\hline
Task & $\tau$ & Natural share & Natural agree. & Forced agree. & Forced conf.\\
\hline
\csname @@input\endcsname Tables/commit_strata.tex
\hline
\end{tabular}
\end{table}

\subsection{Noise Scale in the Continuous Interior}
\label{app:noise-scale}

We measure accumulated explicit noise $N_k$ before each prediction at an unresolved position. It obeys
\begin{equation}
N_0=0,\qquad N_{k+1}=(1-\alpha_k)N_k+\eta_k,
\label{eq:noise-recursion}
\end{equation}
where $\eta_k$ is the Gaussian term in Equation~\ref{eq:sc-transition}. We group observations by the position's actual bridge time in bins of width 0.05. Positions committed after the current prediction contribute that observation, and previously committed positions contribute no further observations.

\begin{figure}[htbp]
\centering
\begin{minipage}{.485\linewidth}\centering
\begin{tikzpicture}
\begin{axis}[scale only axis,width=5.35cm,height=3.7cm,axis line style={black!75},grid=major,grid style={gray!14},label style={font=\scriptsize},tick label style={font=\tiny},title style={font=\small},xmin=0,xmax=1,ymin=0,xtick={0,.25,.5,.75,1},xlabel={Actual bridge time $t$},ylabel={Accumulated noise / embedding},]
\addplot[AccRed,line width=.9pt,solid,mark=*,mark size=1.1pt,mark repeat=4]
table[x=t,y=mean,col sep=comma]{Figures/data/noise_accumulated_noise_to_embedding_humaneval_09.csv};
\addplot[AccRed,line width=.9pt,dashed,mark=square*,mark size=1.1pt,mark repeat=4]
table[x=t,y=mean,col sep=comma]{Figures/data/noise_accumulated_noise_to_embedding_humaneval_10.csv};
\addplot[TpBlue,line width=.9pt,solid,mark=*,mark size=1.1pt,mark repeat=4]
table[x=t,y=mean,col sep=comma]{Figures/data/noise_accumulated_noise_to_embedding_mbpp_09.csv};
\addplot[TpBlue,line width=.9pt,dashed,mark=square*,mark size=1.1pt,mark repeat=4]
table[x=t,y=mean,col sep=comma]{Figures/data/noise_accumulated_noise_to_embedding_mbpp_10.csv};
\addplot[TaskGreen,line width=.9pt,solid,mark=*,mark size=1.1pt,mark repeat=4]
table[x=t,y=mean,col sep=comma]{Figures/data/noise_accumulated_noise_to_embedding_gsm8k_09.csv};
\addplot[TaskGreen,line width=.9pt,dashed,mark=square*,mark size=1.1pt,mark repeat=4]
table[x=t,y=mean,col sep=comma]{Figures/data/noise_accumulated_noise_to_embedding_gsm8k_10.csv};
\end{axis}
\end{tikzpicture}
\end{minipage}
\hfill
\begin{minipage}{.485\linewidth}\centering
\begin{tikzpicture}
\begin{axis}[scale only axis,width=5.35cm,height=3.7cm,axis line style={black!75},grid=major,grid style={gray!14},label style={font=\scriptsize},tick label style={font=\tiny},title style={font=\small},xmin=0,xmax=1,ymin=0,xtick={0,.25,.5,.75,1},xlabel={Actual bridge time $t$},ylabel={Noise innovation / embedding},]
\addplot[AccRed,line width=.9pt,solid,mark=*,mark size=1.1pt,mark repeat=4]
table[x=t,y=mean,col sep=comma]{Figures/data/noise_innovation_to_embedding_humaneval_09.csv};
\addplot[AccRed,line width=.9pt,dashed,mark=square*,mark size=1.1pt,mark repeat=4]
table[x=t,y=mean,col sep=comma]{Figures/data/noise_innovation_to_embedding_humaneval_10.csv};
\addplot[TpBlue,line width=.9pt,solid,mark=*,mark size=1.1pt,mark repeat=4]
table[x=t,y=mean,col sep=comma]{Figures/data/noise_innovation_to_embedding_mbpp_09.csv};
\addplot[TpBlue,line width=.9pt,dashed,mark=square*,mark size=1.1pt,mark repeat=4]
table[x=t,y=mean,col sep=comma]{Figures/data/noise_innovation_to_embedding_mbpp_10.csv};
\addplot[TaskGreen,line width=.9pt,solid,mark=*,mark size=1.1pt,mark repeat=4]
table[x=t,y=mean,col sep=comma]{Figures/data/noise_innovation_to_embedding_gsm8k_09.csv};
\addplot[TaskGreen,line width=.9pt,dashed,mark=square*,mark size=1.1pt,mark repeat=4]
table[x=t,y=mean,col sep=comma]{Figures/data/noise_innovation_to_embedding_gsm8k_10.csv};
\end{axis}
\end{tikzpicture}
\end{minipage}
\par\smallskip{\scriptsize \textcolor{AccRed}{\rule[.4ex]{1em}{.9pt}} HumanEval\quad \textcolor{TpBlue}{\rule[.4ex]{1em}{.9pt}} MBPP\quad \textcolor{TaskGreen}{\rule[.4ex]{1em}{.9pt}} GSM8K\qquad \tikz[baseline=-.5ex]\draw[line width=.9pt] (0,0)--(.4,0); $\tau=0.9$\quad \tikz[baseline=-.5ex]\draw[line width=.9pt,dashed] (0,0)--(.4,0); $\tau=1.0$}
\caption{\textbf{Noise along the continuous trajectory.} Accumulated noise (left) and fresh Gaussian innovation (right), normalized by the current candidate embedding norm. Points show means in actual-time bins of width 0.05, with equal weight per observed sub-block. Solid/dashed curves use $\tau=0.9/1.0$.}
\label{fig:noise-trajectories}
\end{figure}
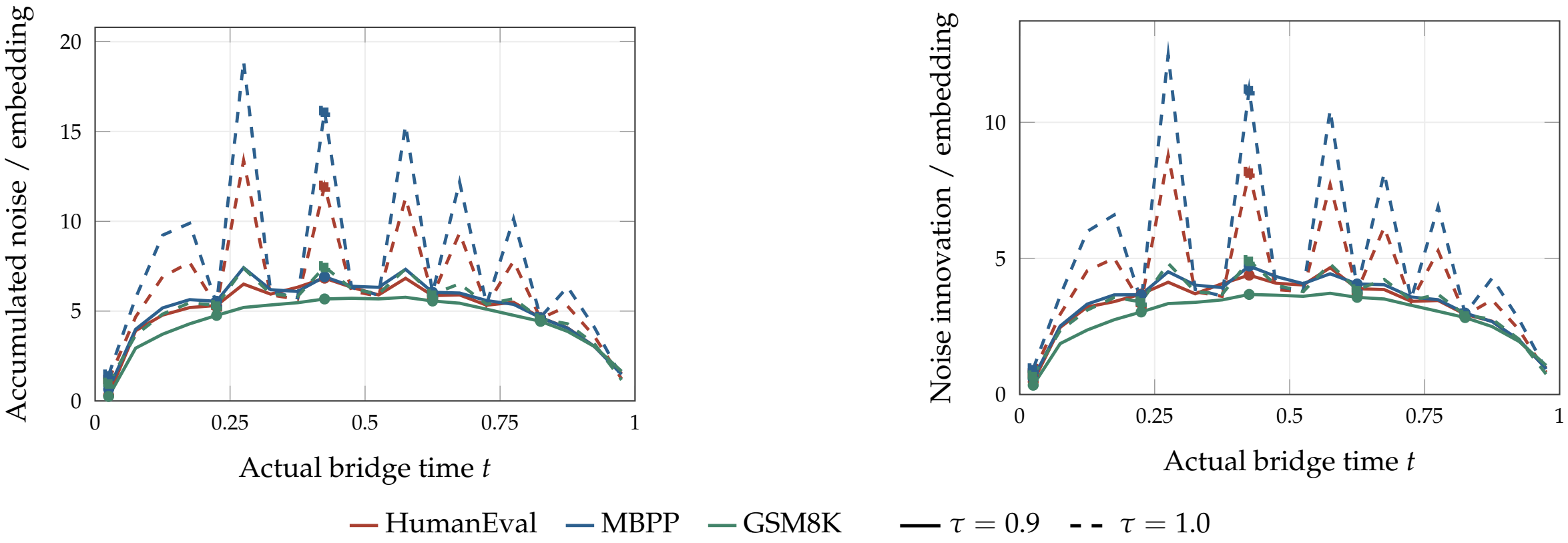

For the current non-mask top-1 token $\hat x_k$, we compute $\|N_k\|_2/\|E_{\hat x_k}\|_2$ and $\|N_k\|_2/\|E_{\hat x_k}-m\|_2$. Norms use FP32 arithmetic in the original embedding coordinates. Ratios are computed per observation, averaged within each sub-block and time bin, and then averaged equally over sub-blocks with observations in that bin. Coverage is the fraction of all valid emitted sub-blocks contributing to a bin. Table~\ref{tab:noise-scale} gives the ranges across the four bins in $[0.4,0.6)$. Figure~\ref{fig:noise-trajectories} also plots the fresh innovation ratio $\|\eta_k\|_2/\|E_{\hat x_k}\|_2$ against the current bridge time.

For 4,096 sampled candidate types among the 15,263 observed types, we also compute the distance $d_{\mathrm{NN}}$ to the nearest other non-mask token embedding by searching the full vocabulary. Ratios use positive distances. In the four interior time bins, accumulated noise is 5.86--7.21 times this distance and fresh innovation is 3.71--4.60 times it. Thus the stochastic updates exceed the local spacing between candidate embeddings.

\begin{table}[htbp]
\centering\footnotesize
\setlength{\tabcolsep}{4pt}
\caption{\textbf{Interior noise at 7B, $S=8$.} Ranges span four time-bin means in $t\in[0.4,0.6)$, with bin width 0.05. Emb., MASK, and NN denote normalization by candidate embedding norm, distance to MASK, and nearest-token distance. NN columns use sampled candidate types. Coverage refers to the noise/embedding statistic.}
\label{tab:noise-scale}
\begin{tabular}{llrrrrr}
\hline
Task & $\tau$ & Noise/emb. & Noise/MASK & Noise/NN & Innovation/NN & Coverage (\%)\\
\hline
\csname @@input\endcsname Tables/noise_scale.tex
\hline
\end{tabular}
\end{table}

\begin{figure}[htbp]
\centering
\begin{minipage}{.485\linewidth}\centering
\begin{tikzpicture}
\begin{axis}[width=5.35cm,height=3.7cm,scale only axis,xlabel={Denoising step},ylabel={Displacement},xmin=1,xmax=32,xtick={1,8,16,24,32},grid=major,grid style={gray!18},tick label style={font=\scriptsize},label style={font=\small},title style={font=\small},title={(a) Endpoint displacement},ymin=0]
\addplot[AccRed,line width=.9pt,solid,mark=*,mark size=1.1pt,mark repeat=4]
table[x=step,y=mean,col sep=comma]{Figures/data/dynamics_posterior_mean_shift_humaneval_09.csv};
\addplot[AccRed,line width=.9pt,dashed,mark=square*,mark size=1.1pt,mark repeat=4]
table[x=step,y=mean,col sep=comma]{Figures/data/dynamics_posterior_mean_shift_humaneval_10.csv};
\addplot[TpBlue,line width=.9pt,solid,mark=*,mark size=1.1pt,mark repeat=4]
table[x=step,y=mean,col sep=comma]{Figures/data/dynamics_posterior_mean_shift_mbpp_09.csv};
\addplot[TpBlue,line width=.9pt,dashed,mark=square*,mark size=1.1pt,mark repeat=4]
table[x=step,y=mean,col sep=comma]{Figures/data/dynamics_posterior_mean_shift_mbpp_10.csv};
\addplot[TaskGreen,line width=.9pt,solid,mark=*,mark size=1.1pt,mark repeat=4]
table[x=step,y=mean,col sep=comma]{Figures/data/dynamics_posterior_mean_shift_gsm8k_09.csv};
\addplot[TaskGreen,line width=.9pt,dashed,mark=square*,mark size=1.1pt,mark repeat=4]
table[x=step,y=mean,col sep=comma]{Figures/data/dynamics_posterior_mean_shift_gsm8k_10.csv};
\end{axis}
\end{tikzpicture}
\end{minipage}
\hfill
\begin{minipage}{.485\linewidth}\centering
\begin{tikzpicture}
\begin{axis}[width=5.35cm,height=3.7cm,scale only axis,xlabel={Denoising step},ylabel={Innovation / drift},xmin=1,xmax=32,xtick={1,8,16,24,32},grid=major,grid style={gray!18},tick label style={font=\scriptsize},label style={font=\small},title style={font=\small},title={(b) Stochastic and drift scales},ymode=log,ymin=1]
\addplot[AccRed,line width=.9pt,solid,mark=*,mark size=1.1pt,mark repeat=4]
table[x=step,y=mean,col sep=comma]{Figures/data/dynamics_innovation_to_drift_humaneval_09.csv};
\addplot[AccRed,line width=.9pt,dashed,mark=square*,mark size=1.1pt,mark repeat=4]
table[x=step,y=mean,col sep=comma]{Figures/data/dynamics_innovation_to_drift_humaneval_10.csv};
\addplot[TpBlue,line width=.9pt,solid,mark=*,mark size=1.1pt,mark repeat=4]
table[x=step,y=mean,col sep=comma]{Figures/data/dynamics_innovation_to_drift_mbpp_09.csv};
\addplot[TpBlue,line width=.9pt,dashed,mark=square*,mark size=1.1pt,mark repeat=4]
table[x=step,y=mean,col sep=comma]{Figures/data/dynamics_innovation_to_drift_mbpp_10.csv};
\addplot[TaskGreen,line width=.9pt,solid,mark=*,mark size=1.1pt,mark repeat=4]
table[x=step,y=mean,col sep=comma]{Figures/data/dynamics_innovation_to_drift_gsm8k_09.csv};
\addplot[TaskGreen,line width=.9pt,dashed,mark=square*,mark size=1.1pt,mark repeat=4]
table[x=step,y=mean,col sep=comma]{Figures/data/dynamics_innovation_to_drift_gsm8k_10.csv};
\end{axis}
\end{tikzpicture}
\end{minipage}
\par\smallskip{\scriptsize \textcolor{AccRed}{\rule[.4ex]{1em}{.9pt}} HumanEval\quad \textcolor{TpBlue}{\rule[.4ex]{1em}{.9pt}} MBPP\quad \textcolor{TaskGreen}{\rule[.4ex]{1em}{.9pt}} GSM8K\qquad \tikz[baseline=-.5ex]\draw[line width=.9pt] (0,0)--(.4,0); $\tau=0.9$\quad \tikz[baseline=-.5ex]\draw[line width=.9pt,dashed] (0,0)--(.4,0); $\tau=1.0$}
\caption{\textbf{Continuous endpoint and update dynamics at 7B, $S=8$.} Left: recorded posterior-endpoint displacement. Right: the per-update innovation/drift ratio on a logarithmic axis. Each point equally weights sub-block means over available observations; the population changes as tokens commit. Colors identify tasks; solid/dashed curves use $\tau=0.9/1.0$.}
\label{fig:continuous-dynamics}
\end{figure}
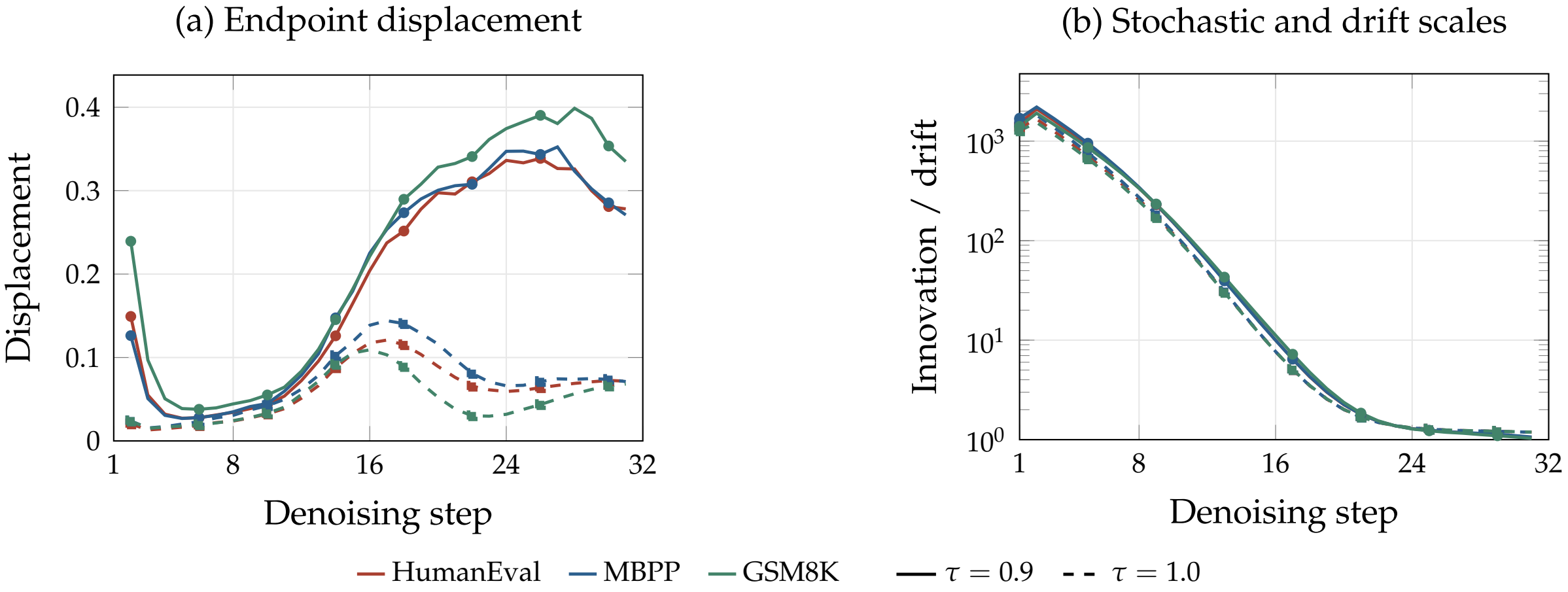

\paragraph{Endpoint movement and update scales.}
Figure~\ref{fig:continuous-dynamics} follows the displacement of the posterior endpoint estimate $q_kE$ and the ratio of fresh Gaussian innovation to deterministic drift. It uses the same trajectories and sub-block averaging as above, restricted to recorded continuous updates. Endpoint means are available at denoising steps 1--31 and displacement records at denoising steps 2--31.

At $\tau=0.9$, the recorded endpoint displacement rises from 0.034--0.044 at denoising step 8 to 0.336--0.374 at denoising step 24 across the three tasks, showing continued adjustment of the endpoint estimate among positions receiving updates. Across both thresholds, the recorded innovation/drift ratio is 7.66--11.20 at denoising step 16 and 1.03--1.19 at denoising step 31. Stochastic perturbations are substantial in the middle of denoising and become comparable to drift near the end.

\subsection{Update Allocation and Forward Time}
\label{app:update-allocation}

We measure how early commitment distributes continuous updates across tokens and sub-block positions. For sub-block $j$ with $n_j$ valid emitted tokens, let $k_{ji}$ be token $i$'s commitment step. Its mean update count is $u_j=n_j^{-1}\sum_i(k_{ji}-1)$. We average $u_j$ equally across valid sub-blocks. Immediate commitment and the fraction receiving continuous updates use the same weighting. Tail sub-blocks use their actual valid token counts and receive one sub-block weight. Prompt positions and positions after EOS are excluded.

Table~\ref{tab:update-timing} reports the update statistics for $S=8$ and $32$. At $S=8$ and $\tau=0.9$, 32.76\% of HumanEval positions and 60.21\% of MBPP positions receive continuous updates under this aggregation. Prefill and cache recomputation account for 5.24\% and 2.94\% of total forward-pass time.

\begin{table}[htbp]
\centering\small
\caption{\textbf{Update allocation and estimated forward-time overhead at 7B.} Immediate and updated are percentages of emitted positions, averaged equally over valid sub-blocks. Overhead is the estimated share of total forward-pass time spent on prompt prefill and block-boundary cache recomputation.}
\label{tab:update-timing}
\begin{tabular}{lllrrrr}
\hline
$S$ & $\tau$ & Task & Immediate (\%) & Updated (\%) & Mean updates & Overhead (\%)\\
\hline
\csname @@input\endcsname Tables/update_timing.tex
\hline
\end{tabular}
\end{table}

Table~\ref{tab:subblock-positions} groups all valid $S=8$ sub-block instances by their position inside the 32-token block. At $\tau=0.9$, mean updates are 4.44 and 4.07 for the first and fourth HumanEval sub-blocks, and 9.32 and 8.73 for MBPP. At $\tau=1.0$, all four positions average approximately 31 updates.

\begin{table}[htbp]
\centering\small
\caption{\textbf{Update allocation by sub-block position.} Each column uses all valid instances at the indicated position, including valid tail sub-blocks.}
\label{tab:subblock-positions}
\begin{tabular}{llrrrr}
\hline
Position & $\tau$ & HE immediate (\%) & HE updates & MBPP immediate (\%) & MBPP updates\\
\hline
\csname @@input\endcsname Tables/subblock_positions.tex
\hline
\end{tabular}
\end{table}

\subsection{LangFlow Adaptation Results}
\label{app:langflow-results}

We test two direct AR adaptations with LangFlow (L1 and L2) and a separate one-pass fine-tuning run from the released LangFlow-OWT checkpoint. Both experiments use our conversion data.

\begin{table}[htbp]
\centering\small
\caption{\textbf{Fixed-noise reconstruction with the original prompt.} Results use live weights at step 6,000 and the same 339 target positions and Gaussian draws for both variants. Top-1 is token reconstruction accuracy in percent.}
\label{tab:ar-langflow-fixed-noise}
\begin{tabular}{lrrrr}
\hline
& \multicolumn{2}{c}{L1} & \multicolumn{2}{c}{L2}\\
$t$ & CE & Top-1 & CE & Top-1\\
\hline
0.00 & 2.310 & 40.71 & 2.109 & 41.59\\
0.02 & 2.235 & 42.18 & 2.040 & 43.36\\
0.05 & 2.006 & 45.72 & 1.858 & 50.15\\
0.10 & 1.389 & 63.42 & 1.316 & 64.90\\
0.20 & 0.331 & 90.27 & 0.349 & 89.68\\
0.40 & 0.024 & 99.12 & 0.031 & 99.71\\
0.60 & 0.002 & 100.00 & 0.021 & 99.41\\
0.80 & 0.002 & 100.00 & 0.045 & 98.53\\
0.95 & 0.036 & 99.71 & 0.628 & 87.91\\
\hline
\end{tabular}
\end{table}

\paragraph{Reconstruction and generation.}
On the 32-batch reconstruction panel of 181,871 target tokens, L1's top-1 rises from 46.91\% to 65.04\% and CE falls from 2.510 to 1.603 between the 1,000- and 6,000-step checkpoints. L2's top-1 rises from 42.52\% to 54.54\% and CE falls from 2.759 to 2.123. These aggregate scores use each variant's own noise distribution, so we use the common noise levels in Table~\ref{tab:ar-langflow-fixed-noise} for comparisons between variants. L2 improves reconstruction at low $t$, with its largest gain of 4.43 points at $t=0.05$. Near the clean end, its top-1 at $t=0.95$ is 11.80 points below L1. At $t=0$, reversing the prompt embeddings reduces top-1 to 3.54\% (L1) and 4.42\% (L2). Zeroing them reduces it to 0.00\% and 0.59\%, respectively. Under causal teacher forcing, the original Qwen model scores 74.15\% top-1 (CE 0.959), compared with 74.44\% (CE 0.923) for L1 and 75.04\% (CE 0.874) for L2 at step 6,000.

At the final live checkpoints, both variants start all 16 responses with an opening reasoning tag. Each variant produces 0/16 closing tags and 0/16 boxed answers across the archived live settings, including the final checkpoints with 16, 32, or 64 denoising steps. Final EMA weights also show weaker reconstruction than live weights under each variant's noise schedule, with top-1 of 14.94\% for L1 and 11.09\% for L2.

The variants learned to recover tokens from fixed corruptions and retained causal prediction accuracy on the diagnostic split. Free generation still failed to complete responses in the requested format. This gap motivates examining the sampling trajectory, including its pure-noise start. The L2 run log records a final Euler interval from $t\approx0.371$ to $0.95$ in the 32-step denoising grid, making discretization another possible contributor.

\paragraph{One-pass LangFlow-OWT fine-tuning.}
The mean training CE over updates 1--1,000, 9,001--10,000, 29,001--30,000, 59,001--60,000, and 65,301--66,300 is 2.5065, 1.5995, 1.4295, 1.3751, and 1.3690, respectively. At step 66,300, the live and EMA outputs on six paired training prompts still contain mathematical and code errors. A problem with reference answer 17.50 yields boxed answers of 7355 (live) and 2345.00 (EMA). For both code prompts, the first fenced Python block fails to parse under either weight setting. All 12 saved sequences contain EOS only at slot 1,024. The recorded GSM result of 0/18 at both 128 and 1,024 denoising steps comes from a separate 1,000-update pilot. The completed one-pass run supplies training-loss and training-prompt diagnostics.

{\linespread{1.04}\selectfont
  \setlength{\parskip}{0.73\baselineskip}
  \setlength{\parfillskip}{0pt plus 1fil}
  \section{Qualitative Examples}
\label{app:qualitative-examples}
\lstdefinestyle{examplecode}{language=Python,basicstyle=\ttfamily\footnotesize,breaklines=true,breakatwhitespace=false,columns=fullflexible,keepspaces=true,showstringspaces=false,frame=single,aboveskip=3pt,belowskip=5pt}

We show nine examples covering the nine score columns in Table~\ref{tab:main-results}, using the SC-dLLM 7B checkpoint at training step 3,000 and evaluation seed 2718. For generation tasks, each example pairs responses to the same prompt at confidence thresholds $\tau=0.9$ and $\tau=1.0$, collected on B200 and H200 GPUs, respectively. Both responses passed the original evaluation metric. The HumanEval and MBPP examples labeled Base+Plus passed both the original and extended tests. IFEval correctness denotes the official prompt-level strict check.

Prompts show the user message, with system messages, MMLU few-shot demonstrations, and code prefills omitted. Generated responses are reproduced verbatim with formatting changes for typesetting. MMLU and GPQA use likelihood-based option scoring, which does not depend on $\tau$; their entries show the correct option selected in both evaluation records.

\subsection{HumanEval}
\label{app:qualitative-humaneval}

\medskip
\noindent\textbf{HumanEval/0 (Base)}\par
\nopagebreak[4]
\smallskip

\noindent\textbf{Prompt.}\par
\nopagebreak[4]
\begin{quote}\small
Please provide a self-contained Python script that solves the following problem in a markdown code block:
\end{quote}
\begin{lstlisting}[style=examplecode]
from typing import List


def has_close_elements(numbers: List[float], threshold: float) -> bool:
    """ Check if in given list of numbers, are any two numbers closer to each other than
    given threshold.
    >>> has_close_elements([1.0, 2.0, 3.0], 0.5)
    False
    >>> has_close_elements([1.0, 2.8, 3.0, 4.0, 5.0, 2.0], 0.3)
    True
    """
\end{lstlisting}

\noindent\textbf{SC-dLLM, $\tau=0.9$.}\par
\nopagebreak[4]
\begin{lstlisting}[style=examplecode]
from typing import List


def has_close_elements(numbers: List[float], threshold: float) -> bool:
    """ Check if in given list of numbers, are any two numbers closer to each other than
    given threshold.
    >>> has_close_elements([1.0, 2.0, 3.0], 0.5)
    False
    >>> has_close_elements([1.0, 2.8, 3.0, 4.0, 5.0, 2.0], 0.3)
    True
    """
    # Sort the list of numbers
    numbers.sort()
    
    # Iterate through the sorted list and check the difference between consecutive numbers
    for i in range(len(numbers) - 1):
        if numbers[i + 1] - numbers[i] < threshold:
            return True
    return False
\end{lstlisting}

\noindent\textbf{SC-dLLM, $\tau=1.0$.}\par
\nopagebreak[4]
\begin{lstlisting}[style=examplecode]
from typing import List


def has_close_elements(numbers: List[float], threshold: float) -> bool:
    """ Check if in given list of numbers, are any two numbers closer to each other than
    given threshold.
    >>> has_close_elements([1.0, 2.0, 3.0], 0.5)
    False
    >>> has_close_elements([1.0, 2.8, 3.0, 4.0, 5.0, 2.0], 0.3)
    True
    """
    # Sort the list of numbers
    numbers.sort()
    
    # Iterate through the sorted list and check between consecutive elements
    for i in range(len(numbers) - 1):
        if numbers[i + 1] - numbers[i] < threshold:
            return True
    return False
\end{lstlisting}

\medskip
\noindent\textbf{HumanEval/2 (Base+Plus)}\par
\nopagebreak[4]
\smallskip

\noindent\textbf{Prompt.}\par
\nopagebreak[4]
\begin{quote}\small
Please provide a self-contained Python script that solves the following problem in a markdown code block:
\end{quote}
\begin{lstlisting}[style=examplecode]
def truncate_number(number: float) -> float:
    """ Given a positive floating point number, it can be decomposed into
    and integer part (largest integer smaller than given number) and decimals
    (leftover part always smaller than 1).

    Return the decimal part of the number.
    >>> truncate_number(3.5)
    0.5
    """
\end{lstlisting}

\Needspace{5\baselineskip}
\noindent\textbf{SC-dLLM, $\tau=0.9$.}\par
\nopagebreak[4]
\begin{lstlisting}[style=examplecode]
def truncate_number(number: float) -> float:
    """ Given a positive floating point number, it can be decomposed into
    and integer part (largest integer smaller than given number) and decimals
    (leftover part always smaller than 1).

    Return the decimal part of the number.
    >>> truncate_number(3.5)
    0.5
    """
    return number - int(number)
\end{lstlisting}

\noindent\textbf{SC-dLLM, $\tau=1.0$.}\par
\nopagebreak[4]
\begin{lstlisting}[style=examplecode]
def truncate_number(number: float) -> float:
    """ Given a positive floating point number, it can be decomposed into
    and integer part (largest integer smaller than given number) and decimals
    (leftover part always smaller than 1).

    Return the decimal part of the number.
    >>> truncate_number(3.5)
    0.5
    """
    return number - int(number)
\end{lstlisting}

\subsection{MBPP}
\label{app:qualitative-mbpp}

\medskip
\noindent\textbf{Mbpp/2 (Base)}\par
\nopagebreak[4]
\smallskip

\noindent\textbf{Prompt.}\par
\nopagebreak[4]
\begin{quote}\small
Please provide a self-contained Python script that solves the following problem in a markdown code block:
\end{quote}
\begin{lstlisting}[style=examplecode]
"""
Write a function to find the shared elements from the given two lists.
assert set(similar_elements((3, 4, 5, 6),(5, 7, 4, 10))) == set((4, 5))
"""
\end{lstlisting}

\noindent\textbf{SC-dLLM, $\tau=0.9$.}\par
\nopagebreak[4]
\begin{lstlisting}[style=examplecode]
def similar_elements(list1, list2):
    # Convert lists to sets to find intersection
    set1 = set(list1)
    set2 = set(list2)
    
    # Find the intersection of both sets
    intersection_set = set1.intersection(set2)
    
    # Convert the set back to a tuple and return
    return tuple(intersection_set)

# Test case
assert set(similar_elements((3, 4, 5, 6), (5, 7, 4, 10))) == set((4, 5))
\end{lstlisting}

\noindent\textbf{SC-dLLM, $\tau=1.0$.}\par
\nopagebreak[4]
\begin{lstlisting}[style=examplecode]
def similar_elements(list1, list2):
    # Convert lists to sets to find intersection
    set1 = set(list1)
    set2 = set(list2)
    
    # Find the intersection of both sets
    intersection_set = set1.intersection(set2)
    
    # Convert the set back to a tuple and return
    return tuple(intersection_set)

# Test case
assert set(similar_elements((3, 4, 5, 6), (5, 7, 4, 10))) == set((4, 5))
\end{lstlisting}

\medskip
\noindent\textbf{Mbpp/3 (Base+Plus)}\par
\nopagebreak[4]
\smallskip

\noindent\textbf{Prompt.}\par
\nopagebreak[4]
\begin{quote}\small
Please provide a self-contained Python script that solves the following problem in a markdown code block:
\end{quote}
\begin{lstlisting}[style=examplecode]
"""
Write a python function to identify non-prime numbers.
assert is_not_prime(2) == False
"""
\end{lstlisting}

\noindent\textbf{SC-dLLM, $\tau=0.9$.}\par
\nopagebreak[4]
\begin{lstlisting}[style=examplecode]
def is_not_prime(n):
    if n <= 1:
        return True
    if n <= 3:
        return False
    if n % 2 == 0 or n % 3 == 0:
        return True
    i = 5
    while i * i <= n:
        if n % i == 0 or n % (i + 2) == 0:
            return True
        i += 6
    return False

# Test cases
assert is_not_prime(2) == False
assert is_not_prime(1) == True
assert is_not_prime(4) == True
assert is_not_prime(9) == True
assert is_not_prime(15) == True
assert is_not_prime(20) == True
assert is_not_prime(29) == False
\end{lstlisting}

\noindent\textbf{SC-dLLM, $\tau=1.0$.}\par
\nopagebreak[4]
\begin{lstlisting}[style=examplecode]
def is_not_prime(n):
    if n <= 1:
        return True
    if n <= 3:
        return False
    if n % 2 == 0 or n % 3 == 0:
        return True
    i = 5
    while i * i <= n:
        if n % i == 0 or n % (i + 2) == 0:
            return True
        i += 6
    return False

# Test cases
assert is_not_prime(2) == False
assert is_not_prime(1) == True
assert is_not_prime(4) == True
assert is_not_prime(9) == True
assert is_not_prime(15) == True
assert is_not_prime(21) == True
assert is_not_prime(25) == True
assert is_not_prime(27) == True
assert is_not_prime(33) == True
assert is_not_prime(39) == True
\end{lstlisting}

\subsection{GSM8K}
\label{app:qualitative-gsm8k}

\medskip
\noindent\textbf{test item 0}\par
\nopagebreak[4]
\smallskip

\noindent\textbf{Prompt.}\par
\nopagebreak[4]
\begin{quote}\small
Question: Janet’s ducks lay 16 eggs per day. She eats three for breakfast every morning and bakes muffins for her friends every day with four. She sells the remainder at the farmers' market daily for \$2 per fresh duck egg. How much in dollars does she make every day at the farmers' market?\\{}
Please reason step by step, and put your final answer within \textbackslash{}boxed\{\{\}\}.
\end{quote}

\noindent\textbf{SC-dLLM, $\tau=0.9$.}\par
\nopagebreak[4]
\begin{quote}\small
To determine how much Janet makes every day at the farmers' market, we need to follow these steps:

1. Calculate the total number of eggs Janet uses each day.\\{}
2. Subtract the number of eggs used from the total number of eggs laid to find out how many eggs she sells.\\{}
3. Multiply the number of eggs sold by the price per egg to find out how much she makes.

First, let's calculate the total number of eggs Janet uses each day. She eats 3 eggs for breakfast and bakes 4 eggs for muffins. Therefore, the total number of eggs used each day is:
\[ 3 + 4 = 7 \]

Next, we subtract the number of eggs used from the total number of eggs laid to find out how many eggs she sells. Janet's ducks lay 16 eggs per day, so the number of eggs she sells each day is:
\[ 16 - 7 = 9 \]

Finally, we multiply the number of eggs sold by the price per egg to find out how much she makes. Each egg is sold for \$2, so the amount she makes each day is:
\[ 9 \times 2 = 18 \]

Therefore, the amount Janet makes every day at the farmers' market is \(\boxed{18}\) dollars.
\end{quote}

\noindent\textbf{SC-dLLM, $\tau=1.0$.}\par
\nopagebreak[4]
\begin{quote}\small
To determine how much Janet makes every day at the farmers' market, we need to follow these steps:

1. Calculate the total number of eggs Janet uses each day.\\{}
2. Subtract the number of eggs used from the total number of eggs laid to find out how many eggs she sells.\\{}
3. Multiply the number of eggs sold by the price per egg to find out how much she makes.

First, let's calculate the total number of eggs Janet uses each day. She eats 3 eggs for breakfast and bakes muffins with 4 eggs. Therefore, the total number of eggs used each day is:
\[ 3 + 4 = 7 \]

Next, we subtract the number of eggs used from the total number of eggs laid to find out how many eggs she sells. The ducks lay 16 eggs per day, so the number of eggs sold each day is:
\[ 16 - 7 = 9 \]

Finally, we multiply the number of eggs sold by the price per egg to find out how much she makes. Each egg is sold for \$2, so the amount she makes each day is:
\[ 9 \times 2 = 18 \]

Therefore, Janet makes \(\boxed{18}\) dollars every day at the farmers' market.
\end{quote}

\Needspace{9\baselineskip}
\subsection{MATH}
\label{app:qualitative-math}

\medskip
\noindent\textbf{algebra (test item 0)}\par
\nopagebreak[4]
\smallskip

\noindent\textbf{Prompt.}\par
\nopagebreak[4]
\begin{quote}\small
Problem:\\{}
How many vertical asymptotes does the graph of $y=\frac{2}{x^2+x-6}$ have?

Please reason step by step, and put your final answer within \textbackslash{}boxed\{\{\}\}.
\end{quote}

\noindent\textbf{SC-dLLM, $\tau=0.9$.}\par
\nopagebreak[4]
\begin{quote}\small
To determine the number of vertical asymptotes of the function \( y = \frac{2}{x^2 + x - 6} \), we need to identify the values of \( x \) that make the denominator zero, as these values will make the function undefined and thus create vertical asymptotes.

First, let's factor the denominator \( x^2 + x - 6 \). We look for two numbers that multiply to \(-6\) and add up to \(1\). These numbers are \(3\) and \(-2\). Therefore, we can factor the quadratic as follows:
\[
x^2 + x - 6 = (x + 3)(x - 2)
\]
So, the function can be rewritten as:
\[
y = \frac{2}{(x + 3)(x - 2)}
\]
Next, we set the denominator equal to zero to find the vertical asymptotes:
\[
(x + 3)(x - 2) = 0
\]
This equation gives us two solutions:
\[
x + 3 = 0 \quad \text{or} \quad x - 2 = 0
\]
Solving these equations, we get:
\[
x = -3 \quad \text{or} \quad x = 2
\]
Therefore, the function \( y = \frac{2}{x^2 + x - 6} \) has vertical asymptotes at \( x = -3 \) and \( x = 2 \).

To confirm that these are indeed vertical asymptotes, we need to check that the numerator does not also zero at these points. The numerator of the function is \( 2 \), which is a constant and never zero. Thus, the function is undefined at \( x = -3 \) and \( x = 2 \), and it has vertical asymptotes at these points.

Therefore, the number of vertical asymptotes of the graph of \( y = \frac{2}{x^2 + x - 6} \) is \(\boxed{2}\).
\end{quote}

\noindent\textbf{SC-dLLM, $\tau=1.0$.}\par
\nopagebreak[4]
\begin{quote}\small
To determine the number of vertical asymptotes of the function \( y = \frac{2}{x^2 + x - 6} \), we need to identify the values of \( x \) that make the denominator zero, as these values will make the function undefined and thus create vertical asymptotes.

First, let's factor the denominator \( x^2 + x - 6 \). We look for two numbers that multiply to \(-6\) and add up to \(1\). These numbers are \(3\) and \(-2\). Therefore, we can factor the quadratic as follows:
\[
x^2 + x - 6 = (x + 3)(x - 2)
\]
So, the function can be rewritten as:
\[
y = \frac{2}{(x + 3)(x - 2)}
\]
Next, we set the denominator equal to zero to find the vertical asymptotes:
\[
(x + 3)(x - 2) = 0
\]
This equation gives us two solutions:
\[
x + 3 = 0 \quad \text{or} \quad x - 2 = 0
\]
Solving these equations, we get:
\[
x = -3 \quad \text{or} \quad x = 2
\]
Therefore, the function \( y = \frac{2}{x^2 + x - 6} \) has vertical asymptotes at \( x = -3 \) and \( x = 2 \).

Since there are two distinct values of \( x \) that make the denominator zero, the number of vertical asymptotes is:
\[
\boxed{2}
\]
\end{quote}

\subsection{IFEval}
\label{app:qualitative-ifeval}

\medskip
\noindent\textbf{item 1019}\par
\nopagebreak[4]
\smallskip

\noindent\textbf{Prompt.}\par
\nopagebreak[4]
\begin{quote}\small
Given the sentence "Two young boys with toy guns and horns." can you ask a question? Please ensure that your response is in English, and in all lowercase letters. No capital letters are allowed.
\end{quote}

\noindent\textbf{SC-dLLM, $\tau=0.9$.}\par
\nopagebreak[4]
\begin{quote}\small
"what are the boys holding and wearing in the sentence?"
\end{quote}

\noindent\textbf{SC-dLLM, $\tau=1.0$.}\par
\nopagebreak[4]
\begin{quote}\small
"what are the boys holding and wearing in the sentence?"
\end{quote}

\Needspace{17\baselineskip}
\subsection{MMLU}
\label{app:qualitative-mmlu}

\medskip
\noindent\textbf{abstract algebra (test item 0)}\par
\nopagebreak[4]
\smallskip

\noindent\textbf{Prompt.}\par
\nopagebreak[4]
\begin{quote}\small
Find the degree for the given field extension Q(sqrt(2), sqrt(3), sqrt(18)) over Q.\\{}
A. 0\\{}
B. 4\\{}
C. 2\\{}
D. 6\\{}
Answer:
\end{quote}

\noindent\textbf{Selected option (both evaluation records).}\par
\nopagebreak[4]
\begin{quote}\small
B. 4
\end{quote}

\Needspace{21\baselineskip}
\subsection{GPQA}
\label{app:qualitative-gpqa}

\medskip
\noindent\textbf{item rec0LlchAeJwY28ZY}\par
\nopagebreak[4]
\smallskip

\noindent\textbf{Prompt.}\par
\nopagebreak[4]
\begin{quote}\small
Question: how many of the following compounds exhibit optical activity?\\{}
1-methyl-4-(prop-1-en-2-yl)cyclohex-1-ene\\{}
2,3,3,3-tetrafluoroprop-1-ene\\{}
di(cyclohex-2-en-1-ylidene)methane\\{}
5-(5-methylhexan-2-ylidene)cyclopenta-1,3-diene\\{}
3-(2-methylbut-1-en-1-ylidene)cyclohex-1-ene\\{}
[1,1'-biphenyl]-3,3'-diol\\{}
8,8-dichlorobicyclo[4.2.0]octan-7-one\\{}
cyclopent-2-en-1-one\\{}
Choices:\\{}
(A) 5\\{}
(B) 6\\{}
(C) 3\\{}
(D) 4\\{}
Answer:
\end{quote}

\noindent\textbf{Selected option (both evaluation records).}\par
\nopagebreak[4]
\begin{quote}\small
(D) 4
\end{quote}

  \par
}
\end{document}